\documentclass[a4paper,11pt]{article}
\usepackage{booktabs}
\usepackage[utf8]{inputenc}
\usepackage[T1]{fontenc}
\usepackage{times}
\usepackage{xspace}
\usepackage{subcaption}
\usepackage{placeins}
\usepackage{indentfirst}
\usepackage{amsmath,amssymb,amsfonts}
\usepackage{bm}

\usepackage[margin=1in]{geometry}
\usepackage{setspace}
\usepackage{enumitem}

\usepackage{graphicx}
\usepackage{xcolor}
\usepackage{tikz}
\usepackage{multirow}
\usepackage{tabularx}
\usepackage{tcolorbox}

\usepackage[numbers,square,sort&compress]{natbib}

\usepackage{url}
\usepackage{hyperref}
\hypersetup{colorlinks=true, linkcolor=blue, citecolor=blue, urlcolor=blue}
\usepackage{cleveref}

\newcommand{\method}{\textsc{InSpatio-R2S2R}\xspace}
\newcommand{\pizero}{$\pi_{0.5}$\xspace}

\newcommand{\code}[1]{\texttt{#1}}

\title{\method: An Open-Source Real-to-Sim-to-Real System for Learning Robot Manipulation from Simulation}

\author{
  \textbf{InSpatio Team}\,{\normalsize(alphabetical order)} \\
  Bo Xu, Buqing Nie, Chupeng Liu, Guofeng Zhang, Haomin Liu, \\
  Haoyang Li, Haoyu Ji, Heng Zhang, Jialin Liu, Miaoyue Wang, \\
  Nan Wang, Qianfan Shen, Shuang Chen, Weijian Xie, Yantong Hao, \\
  Yicheng Zhu, Yifu Wang, Yinchen Tian, Yuhang Chen, Zihao Yuan
}

\date{\vspace{-2.5em}}

\begin{document}
\maketitle

\begin{figure}[!ht]
    \centering
    \includegraphics[width=\textwidth]{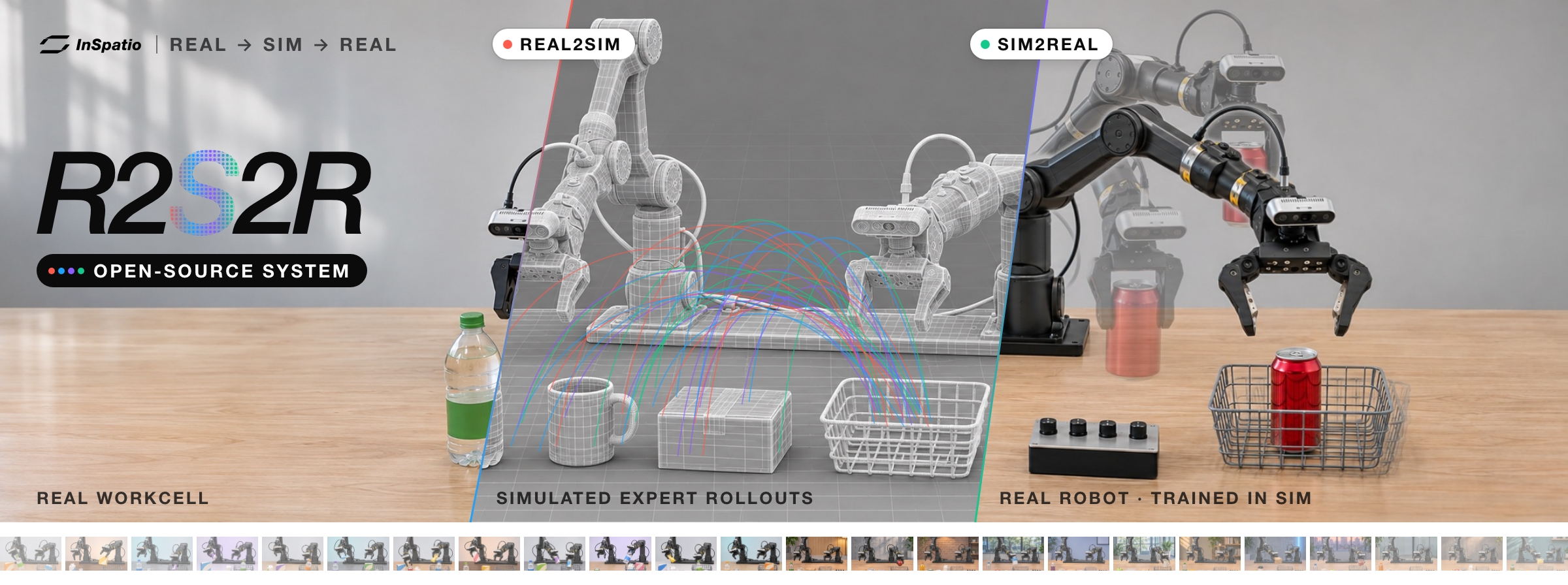}
    \caption{\textbf{\method: real-robot manipulation without real-world demonstrations of the target task.}}
    \label{fig:teaser}
\end{figure}

\begin{abstract}
Simulation scales robot manipulation data with compute rather than human labor.
Given a task scene and a privileged-state planning expert, demonstrations can be generated in parallel without per-trajectory teleoperation.
We introduce \method, an open-source real-to-sim-to-real system for developing manipulation policies in simulation and deploying them zero-shot on physical robots.
The system automatically estimates arm base poses and camera extrinsics to build calibrated workcell twins, and converts real objects into physics-checked simulation assets from a few photos. It also offers a photo-based alternative for workcell reconstruction.
Simulated demonstrations are used to train vision-language-action and world action models, while coding agents write and verify training-free control policies in simulation.
We evaluate all three policy paradigms on a real dual-arm robot in tabletop pick-and-place tasks across a range of objects, placements, and lighting conditions.
All three paradigms are deployed on the real robot without any real-world demonstrations and generalize to objects excluded from training, highlighting the potential of real-to-sim-to-real as a scalable path to robot manipulation.
To support the embodied AI community, we release the system codebase, a simulation evaluation suite, and a library of over 1,000 simulation assets for supermarket products. We generated the entire library with Topos, our proprietary engine, and validated each asset for collision fidelity, drop stability, and grasp hold. A separate coding-agent pipeline enables users to create new assets from photographs. Together, these open tools and assets advance simulation as a scalable paradigm for training the next generation of embodied AI systems.
\end{abstract}

\vspace{10pt}

\noindent\begin{minipage}[b]{\linewidth}
\textbf{Project Website:} \url{https://r2s2r.inspatio.com}

\textbf{GitHub:} \url{https://github.com/inspatio/InSpatio-R2S2R}
\end{minipage}%

\section{Introduction}\label{sec:intro}

Robot manipulation increasingly depends on training data scale~\citep{brohan2023rt,collaboration2023open,kim2024openvla,black2024pi0,black2025pi05}, yet real-world data remain difficult to scale.
Teleoperation requires an operator for every trajectory.
The DROID dataset, for example, comprises 76k demonstrations collected by 50 operators over 12 months~\citep{khazatsky2024droid}.
Handheld grippers~\citep{chi2024universal,lin2024data} and egocentric video~\citep{kareer2024egomimic,hoque2025egodex} remove the robot during collection, yet still need a person for every episode.
Simulation needs neither a physical robot nor a human operator for each episode.
It scales with compute, produces labels automatically, and exposes ground-truth state unavailable on hardware, making it the next major source of manipulation data.

Sim-to-real transfer has a long history, from early domain randomization~\citep{tobin2017domain,peng2017sim,openai2019solving} to recent vision-language-action (VLA) models trained on synthetic data~\citep{deng2025graspvla,tian2025interndata}.
Coding agents and foundation models are making simulated tasks, scenes, and robot code cheap to build~\citep{wang2023gensim,hua2024gensim2,wang2023robogen,yang2023holodeck,katara2023gen2sim,ma2023eureka,liang2022cap,gu2026real2worlds2real,zhang2026cleo}.
A cheap scene, however, is rarely a faithful world.
Real-to-sim reconstruction~\citep{torne2024reconciling,dai2024automated} and generative world models~\citep{nvidia2025cosmos,nvidia2025cosmostransfer} are narrowing the visual gap.
Our Topos~\citep{inspatio2026topos}, QuerySplat~\citep{li2026querysplat}, and \textsc{InSpatio-World}~\citep{team2026inspatioworld} contribute to these directions.
Three other problems, however, still keep transfer brittle.
First, physical parameters such as mass, friction, contact properties, and actuator dynamics cannot be seen in images; they must be measured or randomized, and then validated against the real robot~\citep{wang2026twinscaler,peng2017sim}.
Second, low-level execution details, such as control period, initial gripper opening, and action-chunk scheduling~\citep{zhao2023learning,chi2023diffusion}, can quietly ruin deployment yet are rarely written down or released (Appendix~\ref{app:console}).
Third, calibration, scene building, data generation, training, and deployment remain split across incompatible tools~\citep{starvla2026}, which makes failures hard to diagnose and results hard to reproduce.
Controlled real-robot comparisons between simulated and teleoperated data also remain scarce.

We present \method, an open-source, end-to-end Real-to-Sim-to-Real system that turns a real workcell and photographs of target objects into simulated worlds, develops manipulation policies in simulation, and deploys them on the same physical robot with zero real-world task demonstrations.
Built on a dual-arm AgileX PiPER workcell, the system checks each stage before passing its output downstream.
Every simulated world must pass policy-independent physical checks before generating data. These checks help us investigate whether a failure on hardware stems from the simulated world, the training data, or the policy.
Execution details that matter for deployment, from gripper force and initial opening to control period and chunk scheduling, are recorded alongside the code.
The same setup supports three distinct policy paradigms.
The pretrained VLA \pizero~\citep{black2025pi05} and the world action model INTACT~\citep{sun2026intact,sun2026sadl} learn from the same simulated demonstrations and share a serving interface. A coding agent writes and tests a training-free controller~\citep{liang2022cap} in MuJoCo.

In this first release (v1.0), we evaluate tabletop pick-and-place of everyday objects on the real dual-arm robot.
All three policies transfer to the robot without real-world demonstrations of the task. They differ in how well they generalize to objects held out of task training (Sec.~\ref{sec:exp_main}).
Fine-tuned on 4,400 simulated trajectories covering 22 objects, \pizero succeeds in 92.0\% of in-distribution trials and 80.0\% of trials on held-out objects. Under a lighting shift, the success rate falls to 88.6\% for \pizero, from 80.7\% to 43.2\% for INTACT, and from 81.8\% to 59.1\% for the training-free code policy.
On a subset of six training objects (Sec.~\ref{sec:exp_cost}), \pizero achieves 96.7\% in-distribution success when fine-tuned on 1,200 simulated trajectories, close to the 98.3\% achieved with 180 teleoperated demonstrations. Generating the simulated data took about 45~minutes on eight RTX~PRO~5000 GPUs, while teleoperation took about four operator-hours.
Both ablations use the same 22 training objects and the same number of simulated trajectories (Sec.~\ref{sec:exp_expert}). With the refined expert, removing physics and appearance randomization lowers the success rate of \pizero under the lighting shift from 88.6\% to 40.9\%. With full domain randomization, switching from the earlier expert to the refined expert raises success on held-out objects from 47.5\% to 80.0\%.

We release the system codebase, the simulation evaluation suite, and over 1,000 physics-checked simulation assets generated by Topos, our proprietary engine.
Other teams can purchase the corresponding products off the shelf to reproduce the physical benchmarks on their own hardware. A separate coding-agent pipeline lets users create assets for new objects from a few photographs.

\method records states and actions during real-robot rollouts. We plan to replay failed trials in the workcell twin and compare the simulated trajectories with those recorded on hardware (Sec.~\ref{sec:futurework}).
Discrepancies between the two could help identify errors in the physical model and guide its refinement.
If a failed trial reaches a state missing from the training data, the expert could generate recovery trajectories from that state in simulation. We would then use these trajectories to retrain the policy without further teleoperation.
Because \method separates physics rollouts from rendering, we also plan to test whether \textsc{InSpatio-World} can produce more realistic camera images while keeping simulator states, actions, and task labels fixed.

Our contributions are
(i) an open-source, end-to-end Real-to-Sim-to-Real system with stage-by-stage physical checks and explicit deployment settings (Sec.~\ref{sec:method});
(ii) real-robot evaluation of how three policy paradigms generalize to held-out objects without real task demonstrations, a direct comparison of simulated and teleoperated demonstrations, and ablations of domain randomization and expert refinement (Sec.~\ref{sec:exp}); and
(iii) the system codebase, evaluation suite, coding-agent asset pipeline, and over 1,000 physics-checked simulation assets.

\section{Related Work}\label{sec:related}

\paragraph{Building simulated worlds and data.}
Simulated worlds are constructed through reconstruction or generation. Reconstruction recovers digital twins~\citep{torne2024reconciling,chen2024urdformer,mandi2024real2code} or digital cousins~\citep{dai2024automated} from real-world scans or images, bridges the visual gap through Gaussian splatting~\citep{kerbl20233d,li2024robogsim,qureshi2024splatsim,han2025re3sim,yu2025real2render2real}, including our QuerySplat~\citep{li2026querysplat} and Topos~\citep{inspatio2026topos}, and estimates inertial parameters through robot interaction~\citep{pfaff2025scalable}. Generation offers a complementary route to scale: language models specify tasks, scenes, and rewards~\citep{wang2023gensim,hua2024gensim2,yang2023holodeck,ma2023eureka} and compose scanned, web-scale, or generated assets~\citep{calli2015benchmarking,downs2022gso,deitke2023objaverse,xiang2024structured,zhao2025hunyuan3d,wang2025embodiedgen} into policy-ready environments~\citep{wang2023robogen,katara2023gen2sim,chen2025robotwin2,wang2026embodiedgen}.
Given a simulated world, demonstration augmentation scales a few human demonstrations into large datasets~\citep{mandlekar2023mimicgen,jiang2024dexmimicgen,garrett2024skillmimicgen}. Video models can synthesize robot interactions~\citep{yang2023learning,nvidia2025cosmos}. DreamGen infers actions from generated videos~\citep{jang2025dreamgen}. Our InSpatio-WorldFM~\citep{team2026worldfm} and \textsc{InSpatio-World}~\citep{team2026inspatioworld} support novel-view synthesis and interactive scene exploration, respectively. Generative models can also re-render simulated observations under different visual conditions~\citep{nvidia2025cosmostransfer}.
Policy success alone provides limited evidence of a simulated world's physical fidelity. Before generating demonstrations, \method checks each asset for collision fidelity, drop stability, and grasp retention independently of the policy. The simulator records states, actions, and success labels before rendering.

\paragraph{Sim-to-real transfer and policies.}
Domain randomization of rendering~\citep{tobin2017domain,sadeghi2016cad2rl} and dynamics~\citep{peng2017sim} enables simulation-only training for dexterous manipulation~\citep{openai2018learning,openai2019solving}, while synthetic data supports VLA pretraining~\citep{deng2025graspvla,tian2025interndata}. However, co-training or fine-tuning on real data remains common~\citep{maddukuri2025sim,mu2025robotwin}.
Deployment now spans pretrained VLAs~\citep{team2024octo,kim2024openvla,black2024pi0,black2025pi05,nvidia2025gr00t} with fragmented implementations~\citep{starvla2026}, language-model-generated programs~\citep{liang2022cap,huang2023voxposer,huang2024rekep}, and world action models such as INTACT~\citep{sun2026intact,sun2026sadl}. Action chunking~\citep{zhao2023learning,chi2023diffusion} further complicates execution under inference latency~\citep{black2025real}, but transfer-critical execution configurations often remain implicit.
Evaluation is equally delicate: evaluations with few trials can mislead~\citep{agarwal2021deep,team2025careful,atreya2025roboarena}, while simulated evaluation can track real-world performance as transfer gaps narrow~\citep{li2024evaluating,abouchakra2025real}. We evaluate three policies on one workcell without real-world demonstrations of the target task (Table~\ref{tab:main}). We version their execution configurations and release the simulated worlds as an evaluation suite.

\paragraph{Real-to-sim-to-real systems.}
The closest systems integrate world construction and policy learning into real-to-sim-to-real pipelines.
Real2Worlds2Real coordinates both through a self-improving agent that refines worlds against real observations and distills validated procedures into reusable skills~\citep{gu2026real2worlds2real}.
Cl\'eo, a robot-dev agent, rebuilds the real scene in simulation, trains a policy on demonstrations from a privileged teacher without task-specific human demonstrations, and uses real-robot rollouts to refine the simulation and the data~\citep{zhang2026cleo}.
TwinScaler and RoboExpand reconstruct scenes from real-robot demonstrations, refine physics through replay, and generate synthetic trajectories~\citep{wang2026twinscaler,luo2026roboexpand}.
SimScale derives procedural asset generators from internet images and scales one human demonstration per task in simulation across the generated assets for simulation-only policy training~\citep{dai2026simscale}.
Open-source libraries support simulation~\citep{mittal2025isaaclab,tao2024maniskill3}, data generation~\citep{chen2025robotwin2}, and robot learning~\citep{cadene2026lerobot,starvla2026}, but leave robot-specific integration to individual teams.
Built on Isaac Lab, LeRobot, and StarVLA, \method integrates existing world-construction and data-generation methods into an open pipeline from workcell reconstruction to real-robot deployment, with acceptance checks at every stage.
Topos, our proprietary engine, reconstructs simulation assets from photographs alone. We used it to generate over 1,000 assets for everyday products. Each asset includes a mass estimate that may differ from the product's actual mass. In the default training setup, we randomize object mass around this estimate. Our pipeline does not require the real-robot demonstrations that TwinScaler and RoboExpand use to refine physical parameters.
Our privileged expert plans each trajectory directly from the sampled simulator state without the initial human demonstration used in SimScale.
Complementing the work on agent-driven refinement in Real2Worlds2Real and Cl\'eo, we evaluate three policy paradigms on the same physical workcell. The VLA and the world action model learn from the same Isaac Sim demonstrations. A coding agent writes and tests a training-free controller in a MuJoCo~\citep{todorov2012mujoco} counterpart of the workcell. We release the asset library, system code, execution settings, evaluation suite, and a separate coding-agent pipeline for building new assets.

\section{Method}\label{sec:method}

\begin{figure}[!ht]
    \centering
    \captionsetup{font=small}
    \includegraphics[width=\textwidth]{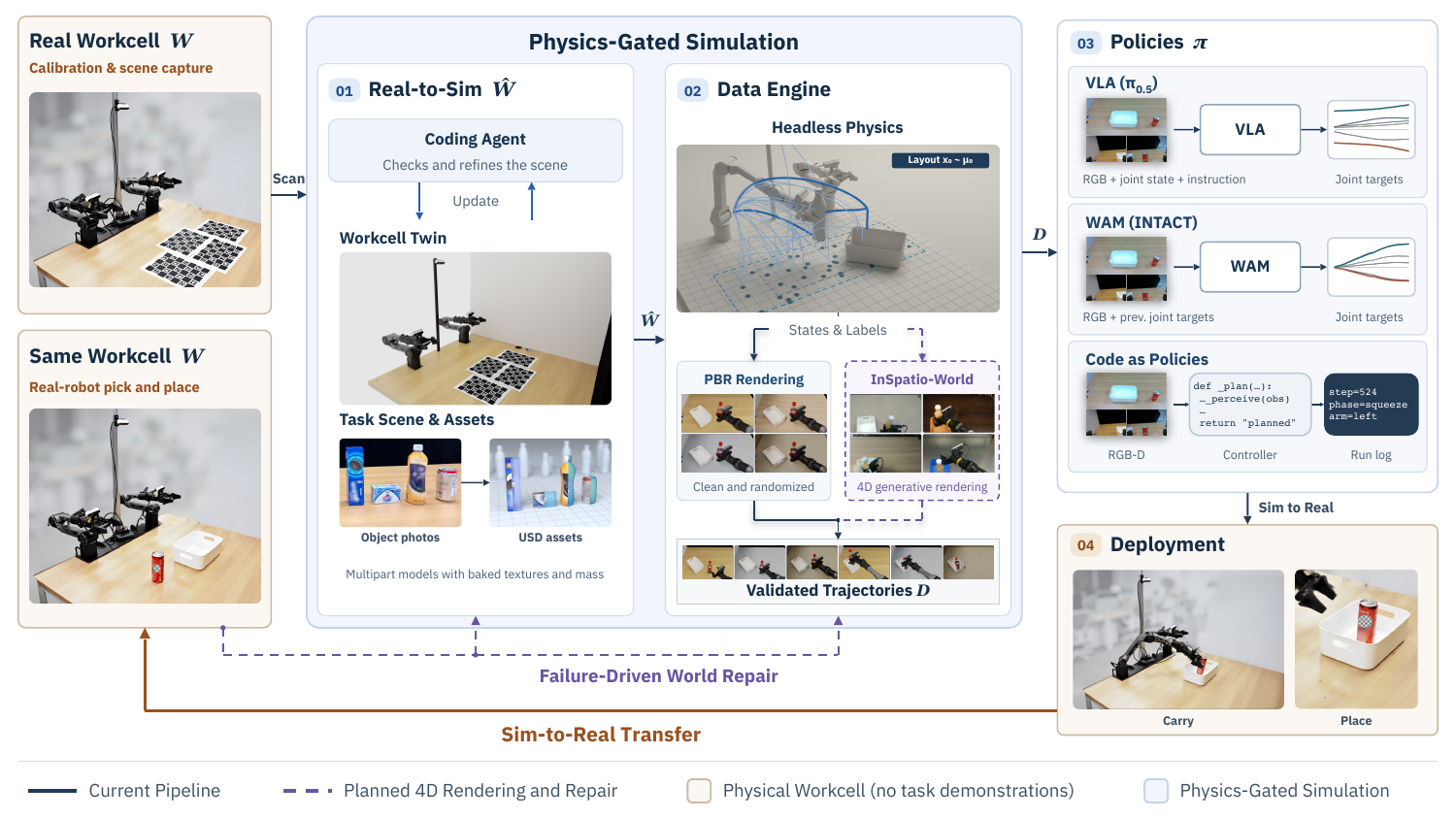}
    \caption{\textbf{Overview of \method.}
    (i)~\emph{Real-to-Sim} combines a calibrated twin of the real workcell $W$ with simulation assets reconstructed from object photographs to build a physics-checked simulated world $\hat{W}$.
    (ii)~\emph{Data Engine} rolls out a privileged expert $\pi_E$ in a headless physics simulator and records states, actions, and success labels $(x,a,s)$ before physically based rendering (PBR). Only validated demonstrations enter $D$.
    (iii)~\emph{Policies} include \pizero, a pretrained VLA fine-tuned on $D$, and INTACT, a world action model (WAM) trained on $D$. A coding agent writes and tests a training-free controller in a MuJoCo counterpart of $\hat{W}$.
    (iv)~\emph{Deployment} runs all three policies on $W$ without real-world demonstrations of the target task. The two learned policies transfer zero-shot. Code as Policies allows supervised hardware measurements for simulator calibration.
    Dashed arrows indicate planned extensions (4D generative rendering with \textsc{InSpatio-World} and failure-driven repair).}
    \label{fig:overview}
\end{figure}

\method transfers a manipulation task from a real workcell to simulation and back to the same robot in four stages (Fig.~\ref{fig:overview}): real-to-sim (Sec.~\ref{sec:real2sim}), data collection in simulation (Sec.~\ref{sec:datagen}), policies trained or written in simulation (Sec.~\ref{sec:policy}), and deployment on the same workcell (Sec.~\ref{sec:deploy}).
We check the outputs of each stage before proceeding. Before data collection, the simulated world must pass policy-independent checks. These checks help us investigate whether a failure on the robot stems from the world, the data, or the policy.

\subsection{System Overview}\label{sec:overview}

We are given a real workcell $W$---a robot, its cameras, and a workspace---and a manipulation task, specified by an instruction and a success test $s_W$ that maps a real-robot episode to $\{0,1\}$.
Without any real demonstration of the task, we seek a policy $\pi$ that maximizes the success rate on $W$,
\begin{equation}
\mathrm{SR}_W(\pi)=\mathbb{E}_{x_0\sim\mu_0,\;\tau\sim\mathrm{Rollout}(\pi,W,x_0)}\bigl[s_W(\tau)\bigr],
\label{eq:objective}
\end{equation}
where $\mathrm{Rollout}(\pi,W,x_0)$ is the distribution of episodes obtained by running $\pi$ on $W$ from an initial scene $x_0$, and $\mu_0$ is the distribution of initial scenes.
Figure~\ref{fig:overview} can be read as the chain
\[
W\xrightarrow{\text{(i)}}\hat{W}\xrightarrow{\text{(ii)}}D\xrightarrow{\text{(iii)}}\pi\xrightarrow{\text{(iv)}}W,
\]
in which $\hat{W}$ combines a workcell twin and a task scene. In this simulated world, the data engine generates a dataset $D$ of task demonstrations, and we develop the policies $\pi$.
None of the three policies in Table~\ref{tab:main} uses real-world demonstrations of the target task. For the two learned policies, \emph{zero-shot transfer} means that we train or fine-tune them on $D$ for this task and deploy them on $W$ without further training on real-world task data. For Code as Policies, supervised, speed-capped hardware trials can supply measurements such as jaw limits and command latency for MuJoCo calibration (Appendix~\ref{app:codepolicy}). Both branches use the calibrated workcell and simulation assets from our library.
We used Topos, our proprietary engine, to generate the library from photographs. A separate coding-agent pipeline lets users create assets for new objects.
Because $D$ and $\pi$ are obtained in simulation, transfer depends on how well $\hat{W}$, with its randomization and sampled layouts, covers the physics and appearance met on $W$ and the initial scenes in $\mu_0$.

\paragraph{Physics before appearance.}
A privileged expert $\pi_E$ is first rolled out in $\hat{W}$ without rendering, under dynamics randomization $\xi_{\mathrm{dyn}}$ around estimated physical priors; a renderer $R$ then produces the camera images, with visual randomization $\xi_{\mathrm{vis}}$ in a subset of episodes:
\begin{equation}
(x_{0:T},a_{0:T})\sim\mathrm{Rollout}(\pi_E,\hat{W}_{\xi_{\mathrm{dyn}}},x_0),\qquad I_t=R(x_t;\xi_{\mathrm{vis}}),
\label{eq:episode}
\end{equation}
where $x_0$ is a layout sampled by the data engine and $x_t$ is the simulator state; $\pi_E$ reads parts of $x_t$, such as object poses and contact forces, that no deployed policy observes.
Because states, actions, and success labels are fixed before $R$ is called, $R$ can be replaced by a generative renderer such as \textsc{InSpatio-World} without changing any of them.
Only episodes that meet the collection criterion ($s=1$, Appendix~\ref{app:datagen}) and pass validation enter $D$.

\paragraph{Three policy paradigms.}
We use the same demonstrations $D$ to fine-tune \pizero and train INTACT. A coding agent writes and tests a training-free controller in a MuJoCo counterpart of $\hat{W}$.

\paragraph{Toward a closed loop.}
Generative rendering with \textsc{InSpatio-World} and a repair loop that feeds real-robot failures back to worlds and data are not part of this release (Sec.~\ref{sec:futurework}).

\subsection{Real-to-Sim}\label{sec:real2sim}\label{sec:twin}\label{sec:assets}

Real-to-sim builds the two parts of $\hat{W}$: a workcell twin, shared by all tasks on the workcell, and a task scene for each task.
It keeps the vendor robot description and the factory camera intrinsics, measures what they leave open, keeps every unmeasured physical parameter as an explicit prior, and never adjusts a measurement to raise a policy's success rate.
Table~\ref{tab:sources} lists where each part of $\hat{W}$ comes from, the evidence for it, and what it leaves unidentified.

\begin{figure}[t]
    \centering
    \captionsetup{font=small}
    {\footnotesize
    \setlength{\tabcolsep}{0pt}
    \begin{tabularx}{\linewidth}{@{}>{\centering\arraybackslash}X >{\centering\arraybackslash}X @{\hspace{0.012\linewidth}} >{\centering\arraybackslash}X >{\centering\arraybackslash}X@{}}
        \emph{Real} & \emph{Sim} & \emph{Real} & \emph{Sim} \\
    \end{tabularx}\par\vspace{2pt}
    }
    \includegraphics[width=\textwidth]{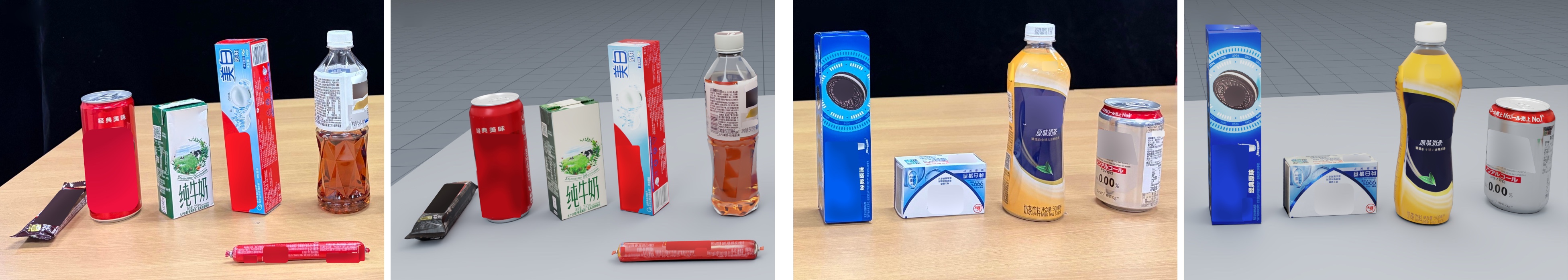}
    \caption{\textbf{Physical objects and their simulation assets.} Photographs (Real) and renderings (Sim) of ten of the 22 training objects. Brand marks are masked.}
    \label{fig:assets}
\end{figure}

\begin{table}[t]
\centering
\small
\setlength{\tabcolsep}{4pt}
\caption{\textbf{Sources of the simulated world.} Where each part of $\hat{W}$ comes from, the evidence for it, and what it leaves unidentified. Calibration errors are measured on held-out stops; Appendices~\ref{app:calib} and~\ref{app:datagen} give details.}
\label{tab:sources}
\begin{tabularx}{\linewidth}{@{}>{\raggedright}p{3.3cm} >{\raggedright}p{2.4cm} >{\raggedright}X >{\raggedright\arraybackslash}p{3.1cm}@{}}
\toprule
Part & Source & Evidence & Not identified \\
\midrule
Robot kinematics and meshes & Vendor, unchanged & -- & Joint offsets \\
\addlinespace[3pt]
Camera intrinsics & Factory & -- & -- \\
\addlinespace[3pt]
Arm bases, hand--eye, head camera & Calibrated & 0.39~px reprojection (head camera); 5.9 and 6.2~mm wrist-chain error (median) & -- \\
\addlinespace[3pt]
Arm joint drives & Damping fitted & RMS tracking error from 0.48--0.61$^\circ$ to $0.06^\circ$ (small, slow, unloaded motions) & Inertia, joint friction, backlash \\
\addlinespace[3pt]
Gripper & Patched & Finger speed matched to the real closing (0.32~s against 0.35~s) & Contact stiffness \\
\addlinespace[3pt]
Object shape and texture & Photographs & Collision against visual surface; drop and grip tests; Fig.~\ref{fig:assets} & Mesh fit to the physical object \\
\addlinespace[3pt]
Object mass & Asset estimate & -- & Actual mass \\
\addlinespace[3pt]
Basket mass & Weighed & -- & -- \\
\addlinespace[3pt]
Friction, restitution & Prior & -- & All values \\
\bottomrule
\end{tabularx}
\end{table}

\paragraph{Workcell twin.}
Our workcell has two AgileX PiPER arms and three Intel RealSense D435 RGB-D cameras: a head camera above the table and one on each wrist.
We estimate the poses of four tabletop ChArUco boards~\citep{garrido2014automatic} from head-camera images. For each arm, we select held-out stops before capture and fit the base pose and hand--eye transform using the remaining stops of a collision-checked calibration tour (Fig.~\ref{fig:calib_setup} and Appendix~\ref{app:calib}).
A second implementation of the solver gives similar errors on the same images. Approaching the same pose along different paths shifts the wrist camera by 3--3.5~mm. These findings suggest that arm kinematics and repeatability contribute to the held-out wrist-chain errors (Table~\ref{tab:sources}). We leave joint offsets unchanged.
Joint damping is fitted to the real arms' responses, whereas the gripper's behavior in contact is not identified.

\begin{figure}[t]
    \centering
    \captionsetup{font=small}
    \begin{tikzpicture}
    \node[anchor=south west, inner sep=0] (img) at (0,0) {\includegraphics[width=\textwidth]{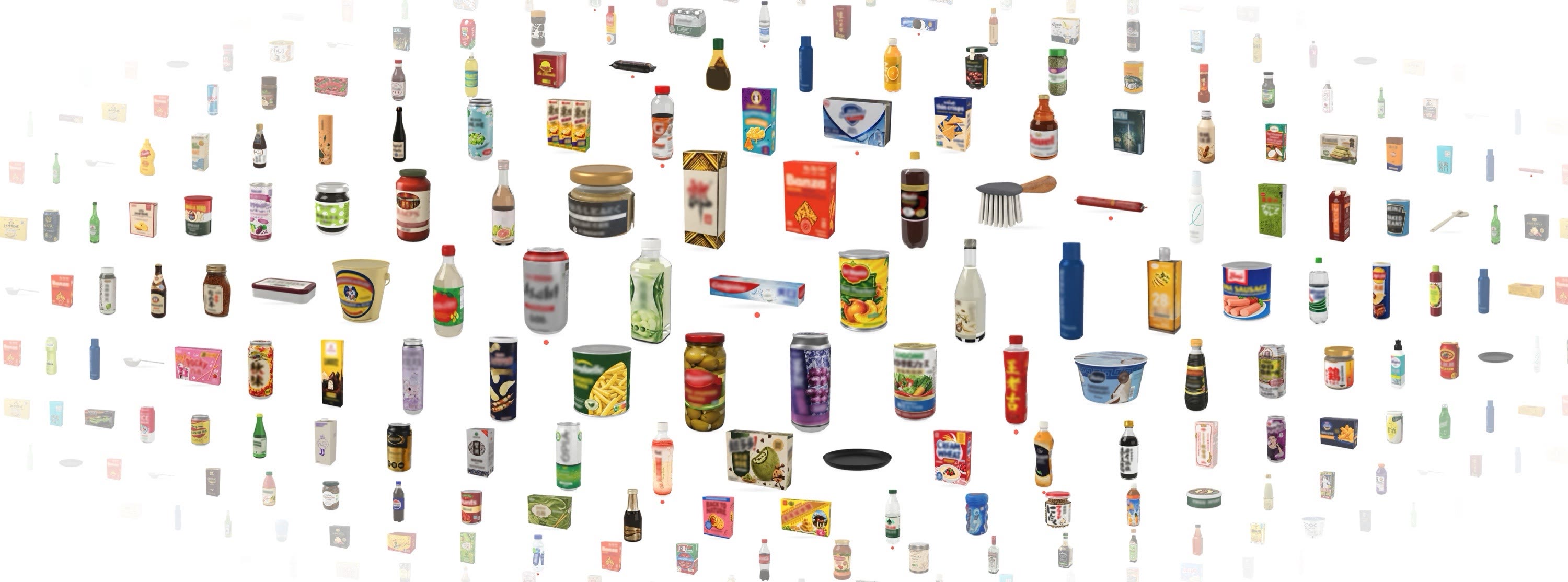}};
    \begin{scope}[x={(img.south east)}, y={(img.north west)}]
      \foreach \x/\y/\r/\o in {0.3793/0.9829/1.06/0.8, 0.5853/0.9417/1.06/0.85, 0.4873/0.9219/1.06/0.8, 0.4033/0.8680/1.21/0.95, 0.5460/0.7379/1.6/1, 0.4220/0.7163/1.6/1, 0.7080/0.6257/1.6/1, 0.9767/0.6984/1.06/0.8, 0.4827/0.4605/1.6/1, 0.3480/0.4129/1.6/1, 0.6477/0.2585/1.6/1, 0.6657/0.1535/1.6/1, 0.4220/0.1382/1.6/1, 0.5690/0.0601/1.21/0.95, 0.3430/0.0144/1.06/0.8}
        \fill[fill={rgb,255:red,250;green,90;blue,76}, fill opacity=\o] (\x,\y) circle[radius=\r pt];
    \end{scope}
    \end{tikzpicture}
    \caption{\textbf{The simulation asset library.} Sample renderings from the library of over 1,000 assets generated by Topos. Red dots mark assets used in our experiments. Some brand marks are blurred.}
    \label{fig:library}
\end{figure}

\paragraph{Task scenes.}
We use \emph{product} for a commercially available item and \emph{object} for the target of manipulation, real or simulated. A \emph{simulation asset} is a reusable digital model specifying geometry, appearance, and physical parameters. Each simulated task scene pairs an instance of the asset with a container.
The released library contains over 1,000 assets for drinks, snacks, condiments, and household goods (Figs.~\ref{fig:assets} and~\ref{fig:library}). Topos has not yet been publicly released.
We use library assets for the 22 training objects (Table~\ref{tab:objects}) and the 10 held-out objects in simulation (Sec.~\ref{sec:exp}). Each asset's mass estimate sets the object's nominal mass.\par
The separate coding-agent pipeline builds new assets from a few photographs. The agent assembles named parts such as carton panels and stepped bottle sections, estimates a camera model for each uncalibrated view, and bakes the visible pixels into textures.
An experimental workflow in the release also reconstructs the workcell environment and objects from a few uncalibrated phone photographs with landmark annotations, anchored to the calibrated arm bases and head camera; real-robot transfer from such worlds has not been tested.

\paragraph{Checks before use.}
We check each asset in isolation for collision fidelity, stability after drops at three tilts, and grasp retention under the conditions of the task (Appendix~\ref{app:datagen}).
A world is then checked where it will be used: its articulation structure, a live probe of joints, gripper contact, and camera mounts in the collection pipeline, one full episode read back frame by frame, and 4~s of free settling (for photo-reconstructed workcells).
Replaying recorded real episodes in a world is supported but has not yet been run under the current calibration.

\subsection{Data Collection in Simulation}\label{sec:datagen}

We generate task demonstrations in simulation without teleoperation.
In data collection, an \emph{episode} is one rollout of the privileged expert in the randomized workcell twin (Eq.~\eqref{eq:episode}).
The recorded states and actions form a \emph{trajectory}.
We pair each validated trajectory with its rendered images to obtain one \emph{simulated demonstration}.

\paragraph{Task definition.}
The robot picks up a target object from the table and places it in a shallow basket (inner cavity $239\times159$~mm, 95~mm rim) in the workcell twin of Sec.~\ref{sec:twin}.
All episodes share the instruction ``Pick up the object and place it in the basket.''
The default dataset covers the 22 training objects in Sec.~\ref{sec:assets} (Fig.~\ref{fig:assets}).
Each episode records three $640\times480$ RGB images (head, left wrist, and right wrist), the 14-dimensional joint state, and the 14-dimensional absolute joint targets at 20~Hz; Sec.~\ref{sec:policy} gives the inputs of each policy.
Physics is simulated at 200~Hz, and the joint targets are interpolated to 100~Hz to match the real controller.
For demonstration collection, we retain an episode only if both grippers have released the object and it has come to rest inside the basket after a short settling period. The object may protrude at most 2~mm beyond the inner walls and must not rest on the rim (Appendix~\ref{app:datagen}).

\paragraph{Initial-state distribution.}
The poses of the object, including its resting face, and of the basket are sampled independently over wide regions of the table, and each sample passes only light geometric checks.
Whether the task is feasible is left to the expert, so the regions can be set wide to increase data diversity; Appendix~\ref{app:datagen} gives the regions (Fig.~\ref{fig:layout}) and the checks (Table~\ref{tab:dr}).

\paragraph{Generation pipeline.}
Generation runs in four stages.
\emph{Plan} assigns each episode a seed, a target object, and a visual mode (clean or randomized), from which all of its random parameters are derived.
\emph{Physics} places the scene, runs the expert without rendering, and keeps the trajectory only if the collection criterion is met.
\emph{Render} replays the recorded joint positions and object and basket poses frame by frame, without stepping the physics, and renders the three cameras; appearance and imaging randomization are applied only in this stage.
\emph{Finalize} exports the accepted episodes in the LeRobot v2.1 format~\citep{cadene2026lerobot}.
Separating physics from rendering makes generation efficient: failed attempts cost no rendering time, and storing the kinematic trajectories independently of images allows re-rendering under a new appearance without re-simulating physics (not yet exposed as a standalone CLI command).
Layouts for which the expert finds no complete plan are replaced before any motion, and execution failures are retried on new layouts (Appendix~\ref{app:datagen}); the accepted data therefore follow the expert's reach rather than the full layout regions.
The 4,400 training trajectories of Sec.~\ref{sec:exp} are generated in about 2.8~h on one server with eight RTX~PRO~5000 GPUs.

\paragraph{Privileged-state expert.}
The expert acts on privileged simulator state: the poses and convex shapes of the object and the basket, the gripper poses, and the magnitude of the net contact force on each gripper finger.
Before moving, it ranks the two arms by proximity and computes a complete plan for the preferred arm, planning the second arm and selecting the higher-scoring plan whenever the first does not clear a high-margin early-accept threshold.
Each grasp and placement candidate is checked for collisions of the whole arm, the wrist camera, and the grasped object with the scene and the idle arm, and the resulting motion follows smooth trajectories (Appendix~\ref{app:datagen}).
After the lift, the expert re-plans the placement from the measured in-hand pose and the current basket pose.
It aborts the episode if the object slips in the gripper or the basket is pushed or tilted.
Because the plan is computed for each sampled initial state, the expert produces diverse rollouts that differ in the arm used, the grasp, and the placement in the basket.
In this work, the expert is developed by coding agents and refined against automated simulation diagnostics and acceptance checks (Appendix~\ref{app:codepolicy}).

\begin{figure}[ht]
    \centering
    \captionsetup{font=small}
    {\footnotesize
    \makebox[0.32895\linewidth]{\emph{Clean}}\hspace{0.01163\linewidth}\makebox[0.65942\linewidth]{\emph{Randomized}}\par\vspace{2pt}
    }
    \includegraphics[width=\linewidth]{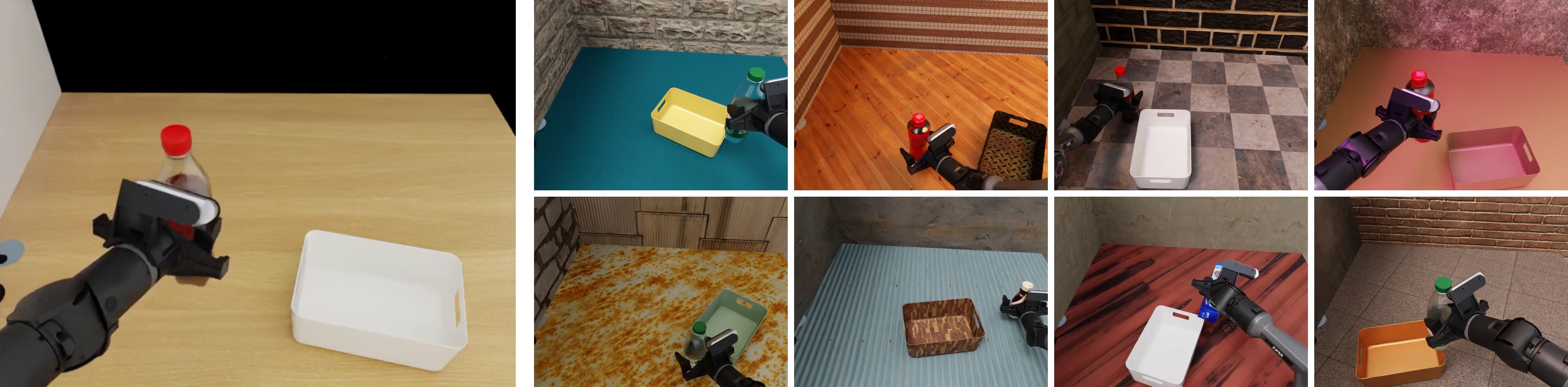}
    \caption{\textbf{Appearance randomization, seen from the head camera.} \emph{Clean:} the calibrated appearance of the workcell. \emph{Randomized:} episodes rendered in the randomized visual mode, with different objects and layouts; the tabletop and wall materials, the basket's color or material, and the lighting change from episode to episode. All frames are taken from the six-object simulated training set (Sec.~\ref{sec:exp_cost}).}
    \label{fig:appearance}
\end{figure}

\paragraph{Domain randomization.}
Table~\ref{tab:dr_summary} summarizes randomization in the default training set. We sample the layout and physical parameters in every episode. We randomize appearance and imaging (Fig.~\ref{fig:appearance}) in 70\% of episodes. The other 30\% keep the calibrated appearance of the workcell.
In randomized episodes, the tabletop and walls use PBR materials, and the basket usually changes color or material. We use strong side lighting or one of five presets, including one with colored lights.
The sampled values of every episode are stored with the dataset, and the exact ranges are listed in Table~\ref{tab:dr} (Appendix~\ref{app:datagen}).

\begin{table}[htbp]
\centering
\small
\caption{\textbf{Randomized factors.} ``Randomized'' denotes the episodes rendered in the randomized visual mode, 70\% of the default training set. Ranges are given in Table~\ref{tab:dr}.}
\label{tab:dr_summary}
\begin{tabularx}{\linewidth}{llXl}
\toprule
Group & Factor & Applied in & Episodes \\
\midrule
\multirow{2}{*}{Layout} & Object position, yaw, rest face & physics, render & all \\
 & Basket position, yaw & physics, render & all \\
\midrule
\multirow{2}{*}{Physics} & Object mass, center of mass, friction, restitution & physics & all \\
 & Basket mass, friction, restitution & physics & all \\
\midrule
\multirow{5}{*}{Appearance} & Tabletop material (161), scale, rotation & render & randomized \\
 & Wall material (116) & render & randomized \\
 & Basket color or material & render & randomized \\
 & Lighting preset (five), intensity, color temperature & render & randomized \\
 & Strong side lighting & render & randomized \\
\midrule
Imaging & Exposure, per-channel gain, noise & render & randomized \\
\bottomrule
\end{tabularx}
\end{table}

\subsection{Policies}\label{sec:policy}

\paragraph{\pizero (StarVLA).}
Our default learned policy is \pizero~\citep{black2025pi05}, fine-tuned with StarVLA~\citep{starvla2026} at a pinned upstream revision using versioned patches rather than a fork.
The model takes three RGB views ($640\times480$, resized and padded to $224\times224$), the 14-D joint state, and a language instruction, and predicts a 30-step chunk (1.5~s at 20~Hz) with 1st--99th percentile (q99) normalization; training, packaging, and serving are detailed in Appendix~\ref{app:policies}.

\paragraph{INTACT.}
INTACT~\citep{sun2026intact,sun2026sadl} encodes the three RGB views into a latent state. From this state and the last joint command, the dynamics model predicts the change in latent state over 32 steps.
The action decoder uses the current and predicted states and the last command to produce 32 joint targets (1.6~s at 20~Hz) in one forward pass. The robot executes the first 16 steps before the next prediction. We train the encoder, predictor, and decoder jointly.
Appendix~\ref{app:policies} details the architecture.

\paragraph{Code as Policies.}
We developed a MuJoCo evaluation harness in which a coding agent writes and tests a Python controller~\citep{liang2022cap}. A hashed task contract specifies the robot model, audited meshes, calibrated RGB-D cameras, and acceptance criteria.
The agent iterates on deterministic development cases and may use supervised hardware measurements to calibrate MuJoCo. The harness freezes a controller for release only after it passes a separate sealed test suite.
For Table~\ref{tab:main}, we ran supervised trials on the robot with the same controller version as in the 22-object example distributed with our code.
At run time, the controller takes color-aligned RGB-D images, has no access to simulator internals, and makes no language model calls. It shares the ROS~2~\citep{macenski2022robot} safety driver with the learned policies (Appendix~\ref{app:codepolicy}).

\subsection{Deployment}\label{sec:deploy}

Deployment separates into three isolated tiers: GPU policy servers, a station console and runtime adapted from EVA-Client (Apache-2.0), and a ROS~2 hardware adapter owning the four SocketCAN buses exclusively.
CI checks verify that neither the station runtime nor the hardware layer depends on PyTorch or on any policy package (Appendix~\ref{app:console}).
Learned policies share one msgpack-over-WebSocket interface for StarVLA, INTACT, and OpenPI servers (including Real-Time Chunking).
For \pizero, an opt-in CUDA Graph mode cuts the steady-state latency on an RTX~4090 from 115.3~ms to 79.0~ms while matching eager outputs bit for bit (Appendix~\ref{app:policies}).

On the station, \pizero defaults to 3~Hz asynchronous inference with linear overlap blending to remove synchronous chunk-boundary oscillation, whereas stateful policies run serially on a fixed clock.
Operators can switch between the schedulers enabled for the selected policy. Both policy rollouts and teleoperated demonstrations are recorded in LeRobot v2.1 format.
Pre-start checks verify hardware bindings, align initial gripper opening to the adapter limit, and probe the server with a synthetic observation for latency and speed-limit headroom.
Four execution details are critical for transfer and are made explicit in the released artifacts and these checks: one control period from data to deployment, the initial gripper opening, the chunk-execution scheduler, and velocity headroom (Appendix~\ref{app:console}).
Motion safety is enforced in the ROS~2 driver independently of the policy: hardware writes are disabled by default, joint targets are clamped and velocity-ramped, a $10^\circ$ tracking error or missed heartbeat halts the arms, and a stop latch requires operator re-arming.
New policies follow an operator-supervised three-stage release: shadow validation, reduced-speed execution, and normal operation.
Inter-arm collision and workspace protection, and software enforcement of the staged release, are on the roadmap.

\FloatBarrier
\section{Experiments}\label{sec:exp}

\providecommand{\ms}[2]{#1{\scriptsize\,$\pm$\,#2}}

We evaluate three policy paradigms (Sec.~\ref{sec:exp_main}), compare simulated and teleoperated demonstrations (Sec.~\ref{sec:exp_cost}), and ablate domain randomization and expert refinement (Sec.~\ref{sec:exp_expert}).

\subsection{Experimental Setup}\label{sec:exp_setup}

\begin{figure}[t]
    \centering
    \captionsetup{font=small}
    {\footnotesize
    \newcommand{\evalcell}[1]{\parbox[t]{0.31585\linewidth}{\centering\scriptsize #1}}
    \newcommand{\evaltile}[1]{\parbox[t]{0.15598\linewidth}{\centering\scriptsize #1}}
    \makebox[\linewidth][l]{\hspace{0.03\linewidth}\makebox[0.31585\linewidth]{ID}\hspace{0.0112\linewidth}\makebox[0.31585\linewidth]{Environment OOD}\hspace{0.0112\linewidth}\makebox[0.31585\linewidth]{Object OOD}}\par\vspace{-1pt}
    \makebox[\linewidth][l]{\hspace{0.03\linewidth}\makebox[0.31585\linewidth]{\scriptsize\emph{training objects, training conditions}}\hspace{0.0112\linewidth}\makebox[0.31585\linewidth]{\scriptsize\emph{training objects, changed environment}}\hspace{0.0112\linewidth}\makebox[0.31585\linewidth]{\scriptsize\emph{held-out objects, training conditions}}}\par\vspace{-5pt}
    \makebox[\linewidth][l]{\hspace{0.03\linewidth}\rule{0.31585\linewidth}{0.3pt}\hspace{0.0112\linewidth}\rule{0.31585\linewidth}{0.3pt}\hspace{0.0112\linewidth}\rule{0.31585\linewidth}{0.3pt}}\par\vspace{3pt}
    \makebox[\linewidth][l]{\makebox[0.03\linewidth][l]{\rotatebox[origin=c]{90}{Simulation}}\raisebox{-0.5\height}{\includegraphics[width=0.97\linewidth]{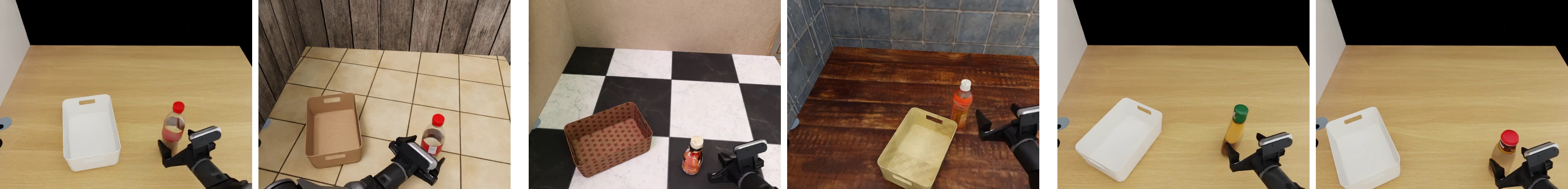}}}\par\vspace{2pt}
    \makebox[\linewidth][l]{\hspace{0.03\linewidth}\evaltile{Clean}\hspace{0.0039\linewidth}\evaltile{Randomized}\hspace{0.0112\linewidth}\evalcell{Held-out textures, colored lights}\hspace{0.0112\linewidth}\evalcell{10 held-out objects}}\par\vspace{5pt}
    \makebox[\linewidth][l]{\makebox[0.03\linewidth][l]{\rotatebox[origin=c]{90}{Real world}}\raisebox{-0.5\height}{\includegraphics[width=0.97\linewidth]{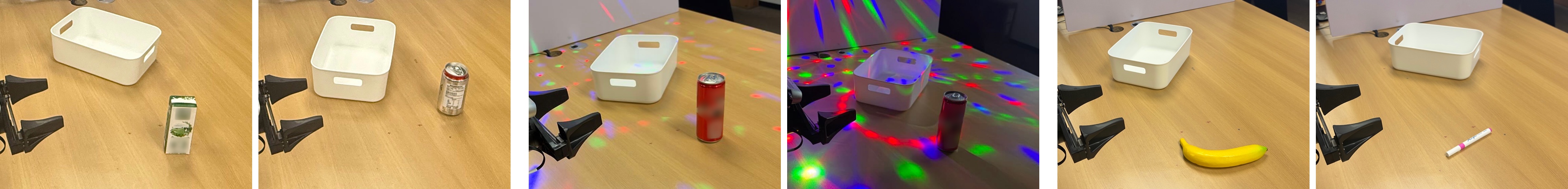}}}\par\vspace{2pt}
    \makebox[\linewidth][l]{\hspace{0.03\linewidth}\evalcell{Unchanged workcell}\hspace{0.0112\linewidth}\evaltile{Disco ball, lights on}\hspace{0.0039\linewidth}\evaltile{Disco ball, lights off}\hspace{0.0112\linewidth}\evalcell{20 held-out objects}}\par
    }
    \caption{\textbf{Evaluation settings in simulation and the real world.} A \emph{clean} episode renders the calibrated workcell without appearance or imaging randomization; a \emph{randomized} episode samples both as in the training data. Table~\ref{tab:eval_settings} lists the factors.}
    \label{fig:eval_settings}
\end{figure}

The default training set covers 22 everyday objects, each corresponding to a distinct product. We generate all 4,400 trajectories in simulation (Sec.~\ref{sec:datagen}), with 200 per object and a shared task instruction.
We evaluate one in-distribution (ID) and two out-of-distribution (OOD) settings in simulation and on the robot (Fig.~\ref{fig:eval_settings}). A trial is one policy rollout.
\emph{ID} trials use the objects from the training demonstrations under standard conditions.
\emph{Environment OOD} trials use the same objects. We vary the tabletop, walls, basket appearance, and lighting in simulation. A rotating disco ball casts colored light on the real workcell.
\emph{Object OOD} trials use ID visual conditions and objects held out of task training. We test 10 objects in simulation using library assets and 20 on the robot, including packaged foods, fruit, and household items (Table~\ref{tab:objects}).
For \pizero and INTACT in Isaac Sim, we split ID and object OOD trials evenly between clean and randomized renderings for each seed.
Each episode is limited to 60~s of simulated time. The simulation pauses during policy inference.
For object OOD in Isaac Sim, the protocol specifies 100 episodes per seed, ten per object.
On hardware, each policy in Table~\ref{tab:main} is evaluated in 88 ID, 44 environment OOD, and 40 object OOD trials.
The six-object comparison uses 60 ID trials per policy.
A real-robot trial counts as successful if the target object is in the basket at the end of the trial.
Appendix~\ref{app:exp_details} details the objects, layouts, perturbations, and evaluation protocol.

\subsection{Implementation Details}\label{sec:impl}
Except for the teleoperated baseline in Sec.~\ref{sec:exp_cost}, we use only simulated demonstrations for task-specific training and fine-tuning. We generate them with Isaac Sim~6.2 and Isaac Lab~3.0~\citep{mittal2025isaaclab}.
We fine-tune the default \pizero (3.3B parameters) from its public checkpoint with StarVLA for 6 epochs at a global batch size of 400. The other \pizero runs in Tables~\ref{tab:cost} and~\ref{tab:expert} use the same optimizer and learning-rate schedule.
In closed-loop simulation, \pizero executes 15 of 30 predicted steps and INTACT 16 of 32 before the next inference.
Appendix~\ref{app:exp_details} gives training settings (Table~\ref{tab:train_cfg}) and hardware.

\subsection{Qualitative Real-Robot Rollouts}\label{sec:exp_qual}

\begin{figure}[t]
    \centering
    \captionsetup{font=small}
    {\footnotesize
    \setlength{\tabcolsep}{2pt}
    \begin{tabularx}{\linewidth}{@{}>{\centering\arraybackslash}X>{\centering\arraybackslash}X>{\centering\arraybackslash}X>{\centering\arraybackslash}X@{}}
        \emph{Approach} & \emph{Grasp} & \emph{Lift \& Transport} & \emph{Place} \\
        \midrule
    \end{tabularx}
    \vspace{1pt}

    \raggedright
    \textbf{(a) Training object:} tea bottle on the dual-arm workcell\par\vspace{2pt}
    \includegraphics[width=\linewidth]{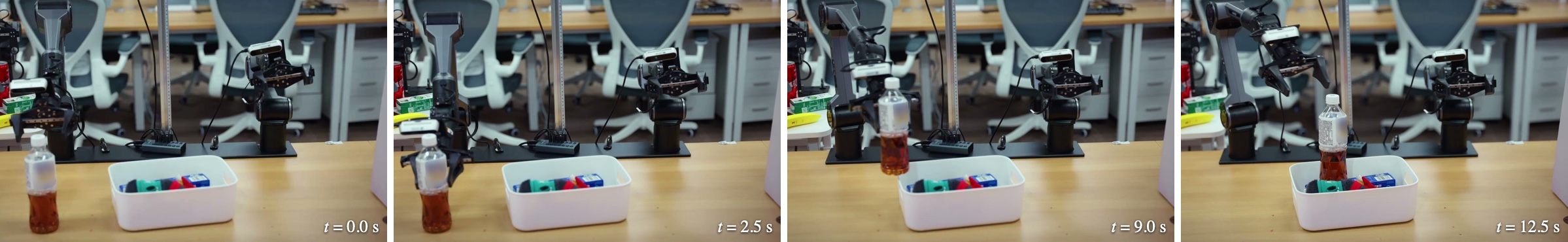}\par\vspace{5pt}

    \textbf{(b) Held-out object, deformable:} soft tissue pack\par\vspace{2pt}
    \includegraphics[width=\linewidth]{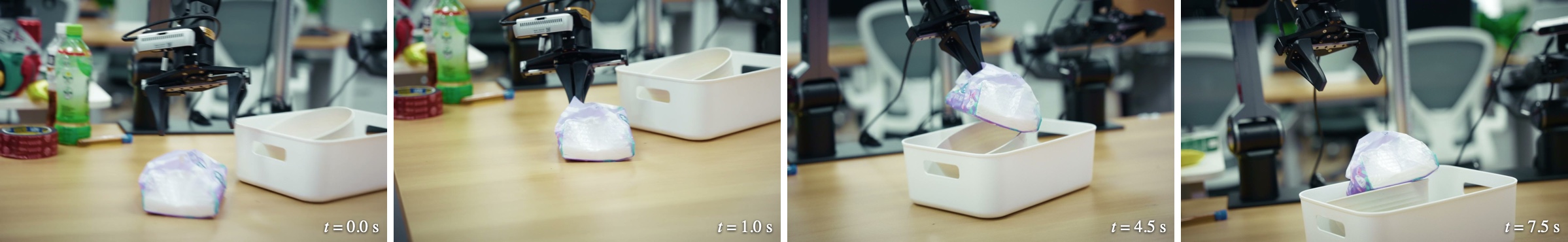}\par\vspace{5pt}

    \textbf{(c) Held-out object, thin and flat:} black cable tie ($\approx$1.5~mm thick)\par\vspace{2pt}
    \includegraphics[width=\linewidth]{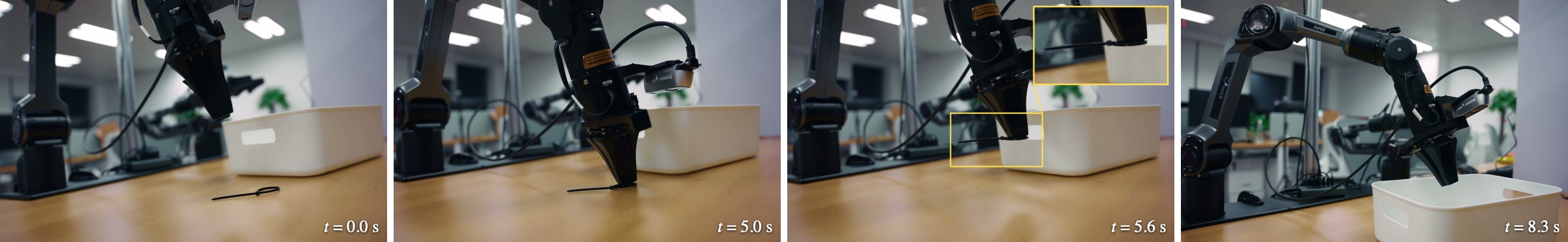}\par\vspace{5pt}

    \textbf{(d) Held-out object under a lighting shift:} orange under rotating colored lights in a dark room\par\vspace{2pt}
    \includegraphics[width=\linewidth]{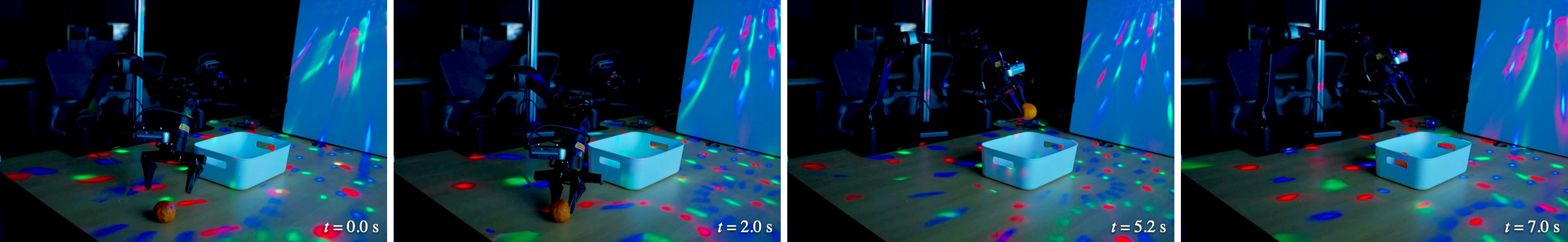}
    }
    \caption{\textbf{Qualitative real-robot rollouts of \pizero.} After fine-tuning on 4,400 simulated trajectories across 22 rigid objects, \pizero transfers zero-shot to the dual-arm AgileX PiPER workcell. Examples show (a)~a training object, (b)~a soft tissue pack, (c)~a flat cable tie, and (d)~an orange under rotating colored lights. Objects (b)--(d) were held out of task training. The inset magnifies the fingertip pinch during lift. Timestamps start at approach.}
    \label{fig:real_rollouts}
\end{figure}

Figure~\ref{fig:real_rollouts} shows how \pizero varies its grasp with object geometry. These examples are separate from the quantitative evaluation in Sec.~\ref{sec:exp_setup}.
The robot grasps the tea bottle (a) around its body and places it upright in a partially filled basket. The soft tissue pack (b) deforms around the fingers during a top-down grasp. For the cable tie (c), the fingertips close at table level.
The tie is about 1.5~mm thick. Among the assets for the 22 training objects, the smallest bounding-box dimension is 18~mm (the ham sausage).
In (d), the robot picks up an orange under rotating colored lights in a dark room.

\subsection{Sim-to-Real Transfer Across Policy Paradigms}\label{sec:exp_main}

\begin{table}[t]
\centering
\small
\setlength{\tabcolsep}{3pt}
\caption{\textbf{Success rates (\%) in simulation and on the real robot.} No policy uses real-world task demonstrations. The learned policies share 4,400 simulated demonstrations across 22 objects. $^{\ast}$Code as Policies permits hardware measurements for MuJoCo calibration. Its robot trials are supervised (Appendix~\ref{app:codepolicy}).}
\label{tab:main}
\begin{tabular*}{\linewidth}{@{\extracolsep{\fill}}lcccccc}
\toprule
 & \multicolumn{3}{c}{Simulation success rate (\%)} & \multicolumn{3}{c}{Real-world success rate (\%)} \\
\cmidrule(lr){2-4}\cmidrule(lr){5-7}
Policy & ID & OOD (Env.) & OOD (Obj.) & ID & OOD (Env.) & OOD (Obj.) \\
\midrule
\pizero                     & 96.0 & 95.0 & 67.0 & 92.0 & 88.6 & 80.0 \\
INTACT                 & 91.7 & 61.0 & 45.7 & 80.7 & 43.2 & 50.0 \\
Code as Policies$^{\ast}$   & 75.7 & 73.0 & 51.0 & 81.8 & 59.1 & 52.5 \\
\bottomrule
\end{tabular*}
\end{table}

We use the same simulated demonstrations to fine-tune the pretrained \pizero policy and train INTACT. Both policies transfer zero-shot to the robot. For Code as Policies~\citep{liang2022cap}, our coding agent used only Qwen4-Max~\citep{qwen4} to develop the controller in MuJoCo~\citep{todorov2012mujoco}, which allows parallel testing on CPUs.

From simulation to hardware, ID success drops by 4.0 percentage points for \pizero and 11.0 for INTACT (Table~\ref{tab:main}). Trained from scratch on 4,400 simulated demonstrations, INTACT (about 18M parameters) succeeds in 80.7\% of ID trials on the robot.

The two learned policies differ most under the lighting shift. INTACT's success rate falls to 43.2\%, while that of \pizero declines from 92.0\% to 88.6\%. For Code as Policies, success drops from 81.8\% to 59.1\% (26/44). The two learned policies differ in pretraining, size, and architecture, so we cannot isolate the effect of any one factor.
On held-out objects, \pizero, INTACT, and Code as Policies achieve 80.0\%, 50.0\%, and 52.5\% success on the robot, respectively. The sets differ (10 objects in simulation, 20 on the robot), limiting direct comparison.

\subsection{Simulated and Teleoperated Demonstrations}\label{sec:exp_cost}

\begin{table}[t]
\centering
\small
\setlength{\tabcolsep}{4pt}
\caption{\textbf{Training \pizero with simulated and teleoperated demonstrations.} Collection time denotes operator-hours for teleoperation and measured wall-clock time on eight RTX~PRO~5000 GPUs for simulation. Cycle time is the mean over successful real-world ID trials.}
\label{tab:cost}
\begin{tabular*}{\linewidth}{@{\extracolsep{\fill}}clrc c ccc}
\toprule
\multicolumn{4}{c}{Training data} & & \multicolumn{3}{c}{Real-world success rate (\%)} \\
\cmidrule(lr){1-4}\cmidrule(lr){6-8}
Objects & Source & \#Demos & Collection time & Cycle time (s) & ID & OOD (Env.) & OOD (Obj.) \\
\midrule
6  & Real (teleop.) & 180   & $\approx$4~h & 19.5 & 98.3 & 95.5 & 90.0 \\
6  & Sim            & 1,200 & $\approx$45~min & 12.0 & 96.7 & 90.9  & 92.5 \\
\bottomrule
\end{tabular*}
\end{table}

We fine-tune \pizero on two datasets covering the same six objects (Table~\ref{tab:cost}). Collecting 180 teleoperated demonstrations took about four operator-hours. Generating 1,200 simulated demonstrations took about 45~minutes on eight RTX~PRO~5000 GPUs.
The policy fine-tuned on simulated data had one fewer success in 60 ID trials, two fewer in 44 lighting-shift trials, and one more in 40 held-out-object trials. Successful ID trials took 12.0~s on average with simulated data and 19.5~s with teleoperated data.

\subsection{Ablations of Domain Randomization and Expert Refinement}\label{sec:exp_expert}

\begin{table}[t]
\centering
\small
\caption{\textbf{Expert refinement and domain randomization for \pizero.} Each variant is fine-tuned on 4,400 simulated trajectories for the same 22 objects. $\times$ denotes the earlier expert or randomization of layout and resting face only. Env.\ and Obj.\ denote environment and object shifts.}
\label{tab:expert}
\setlength{\tabcolsep}{2.5pt}
\begin{tabular*}{\linewidth}{@{\extracolsep{\fill}}cc ccc ccc}
\toprule
\multicolumn{2}{c}{Training data} & \multicolumn{3}{c}{Simulation success rate (\%)} & \multicolumn{3}{c}{Real-world success rate (\%)} \\
\cmidrule(lr){1-2}\cmidrule(lr){3-5}\cmidrule(lr){6-8}
\shortstack{Expert\\refinement} & \shortstack{Domain\\randomization} & ID & OOD (Env.) & OOD (Obj.) & ID & OOD (Env.) & OOD (Obj.) \\
\midrule
\checkmark & $\times$   & 94.0 & 55.3 & 37.0 & 56.8 & 40.9 & 55.0 \\
$\times$   & \checkmark & 93.7 & 92.7 & 47.3 & 72.7 & 75.0 & 47.5 \\
\checkmark & \checkmark & 96.0 & 95.0 & 67.0 & 92.0 & 88.6 & 80.0 \\
\bottomrule
\end{tabular*}
\end{table}

\paragraph{Domain randomization.} Each run with the refined expert uses 4,400 simulated trajectories for the same 22 objects (Table~\ref{tab:expert}). In the layout-only variant, we vary the poses of the object and basket, including the object's resting face where applicable. We retain each asset's physical parameters and render all episodes in clean mode.
On ID trials, adding physics and appearance randomization raises success by 2.0 percentage points in simulation and by 35.2 points on hardware (56.8\% to 92.0\%). Under the lighting shift on the robot, success rises from 40.9\% to 88.6\%. In simulation, the gains under the environment and object shifts are 39.7 and 30.0 points, respectively.

\paragraph{Expert refinement.} The earlier expert uses a horizontal side grasp and omits the candidate collision checks and in-hand replanning described in Sec.~\ref{sec:datagen}. Under full domain randomization, each expert generates 4,400 simulated demonstrations covering the same 22 objects, with 30\% clean and 70\% randomized renderings.
On the robot, the policy trained on the refined expert's demonstrations achieves higher success rates in all three settings. The largest gain is on held-out objects, from 47.5\% to 80.0\% (+32.5 percentage points).

\section{Discussion and Conclusions}\label{sec:conclusion}

We present \method, an open-source Real-to-Sim-to-Real system that builds physics-checked simulated worlds from a calibrated workcell and deploys manipulation policies back to the same robot.
On a dual-arm AgileX PiPER workcell, all three policies in Table~\ref{tab:main} pick and place held-out objects without real-world demonstrations of the target task.
The two learned policies, \pizero and INTACT, transfer zero-shot after task-specific training on the same simulated demonstrations. A coding agent based on Qwen4-Max developed the training-free controller in MuJoCo. Using the same workflow, coding agents based on more capable models could produce controllers with higher real-world success rates.
The \pizero policies fine-tuned on simulated and teleoperated demonstrations of the same six objects differ by one or two successes per setting. In both ablations, we fine-tune \pizero exclusively on simulated demonstrations involving the same 22 objects. On the robot, adding physics and appearance randomization raises success under a lighting shift from 40.9\% to 88.6\%. With full domain randomization, expert refinement raises success on held-out objects from 47.5\% to 80.0\%.
In deployment trials, we observed sensitivity to gripper force and timing, control period, initial gripper opening, and action-chunk scheduling (Appendix~\ref{app:console}).
We release the system codebase, evaluation suite, a coding-agent pipeline for creating new assets, and over 1,000 physics-checked simulation assets generated by Topos.
Other teams can use the same assets and interface to reproduce physical benchmarks and test new policies.

\subsection{Limitations}\label{sec:limitation}
\begin{itemize}[leftmargin=*, itemsep=2pt]
\item \textbf{Task and platform scope.} This first release (v1.0) covers single-object tabletop pick-and-place on one dual-arm workcell; dense clutter, contact-rich skills, and other robot platforms are not tested.
\item \textbf{Unidentified physics.} Contact stiffness, surface friction, joint inertia, and backlash rely on priors or randomization rather than hardware identification (Table~\ref{tab:sources}).
\item \textbf{Workcell protection.} Inter-arm collision checking, workspace protection, and software enforcement of the staged release (Sec.~\ref{sec:deploy}) are not yet in the runtime; until they are, new policies must run under operator supervision.
\end{itemize}

\subsection{Future Work}\label{sec:futurework}
The two extensions outlined in Sec.~\ref{sec:intro} build on the states and actions recorded during real and simulated rollouts.
\begin{itemize}[leftmargin=*, itemsep=2pt]
\item \textbf{Learning from real failures.} We plan to compare failed trials with replays in the twin to investigate possible modeling errors. When a failure occurs in a state absent from the training data, the expert could generate recovery trajectories for retraining~\citep{ross2010reduction,zhang2026cleo}.
\item \textbf{Generative rendering.} We will test whether \textsc{InSpatio-World}~\citep{team2026inspatioworld} can narrow the visual gap between simulated and real camera images while keeping simulator states, actions, and task labels fixed (Eq.~\eqref{eq:episode}).
\item \textbf{Harder tasks and other robots.} Adding contact-parameter identification and runtime safety guards will support cluttered multi-object scenes, coordinated bimanual manipulation, and contact-rich tasks, alongside validation on other robots.
\end{itemize}

\section*{Acknowledgment}

We thank RoboParty for their support during the training and integration of INTACT, and the developers of StarVLA, LeRobot, Isaac Lab, and MuJoCo for their open-source software.

The station runtime, console, and ROS~2 PiPER driver are adapted from EVA-Client, with configuration utilities inherited from MMEngine and MessagePack array serialization from openpi-client. The code from all three projects is licensed under the Apache License, Version~2.0.

{\small
\setlength{\bibsep}{2.5pt}
\bibliographystyle{unsrtnat}
\bibliography{refs}

@article{gu2026real2worlds2real,
  title   = {{Real2Worlds2Real: Scaling Self-Improving Agentic Real2Sim2Real for Robot Manipulation}},
  author  = {Gu, Jinzhong and Chen, Jiakai and Cao, Xinyi and Shen, Yan and Sui, Hangke and Zheng, Shutian and Xiao, Xiang and Lu, Haoran and Xu, Fan and Shi, Lu and Shi, Daochen and Zhang, Ruihua and Zhan, Wei and Tomizuka, Masayoshi and Wu, Ruihai},
  journal = {arXiv preprint arXiv:2611.31098},
  year    = {2026}
}

@article{zhang2026cleo,
  title   = {{Cl{\'e}o: From Robot-Use To Robot-Dev Agents}},
  author  = {Zhang, Junyi and Xiao, Wenli and Wang, Zihan and Ge, Jiaxin and Fu, Chuyao and Jiang, Haozhe and Zheng, Ken and Yin, Shaofeng and Li, Xiuyu and Abbeel, Pieter and Shi, Guanya and Darrell, Trevor and Kanazawa, Angjoo and Feng, Haiwen},
  journal = {arXiv preprint arXiv:2612.07934},
  year    = {2026}
}

@article{wang2026twinscaler,
  title   = {{TwinScaler: Scaling Up Real-world Robot Demonstrations via Automated Digital Twin Reconstruction, Identification, and Simulation}},
  author  = {Wang, Wenbo and Wei, Fangyun and Xu, Siyu and Lyu, Chenghan and Wang, Shengjie and Wang, Jianyi and Zhao, Jinjing and Wang, Yunke and Yang, Jiaolong and Guo, Baining and Xu, Chang},
  journal = {arXiv preprint arXiv:2611.41005},
  year    = {2026}
}

@article{luo2026roboexpand,
  title   = {{RoboExpand: A Real2Sim2Real Data Engine with Agentic Reconstruction and Multi-View Video Generation}},
  author  = {Luo, Yifan and Wu, Xin and Ren, Xiancong and Deng, Chenhui and Ma, Huimin and Sun, Jianxin and Sun, Yifan and Zhang, Qinfan and Dong, Han and Xu, Jin and Liu, Zhiheng and Sun, Chen and Dai, Yong and Su, Bing and Ju, Xiaozhu},
  journal = {arXiv preprint arXiv:2611.36418},
  year    = {2026}
}

@article{dai2026simscale,
  title   = {{SimScale: Agentic Simulation Data Scaling for Sim-to-Real Policy Learning}},
  author  = {Dai, Tianyuan and Lin, Kevin and Jiang, Yunfan and Liu, Minghuan and Xu, Junhong and Tran, Justin and Nguyen, Benjamin and Huang, Yingrui and Fan, Linxi and Mandlekar, Ajay and Zhu, Yuke},
  journal = {arXiv preprint arXiv:2611.41502},
  year    = {2026}
}

@inproceedings{black2025pi05,
  title     = {{$\pi_{0.5}$: a Vision-Language-Action Model with Open-World Generalization}},
  author    = {Black, Kevin and Brown, Noah and Darpinian, James and Dhabalia, Karan and Driess, Danny and Esmail, Adnan and Equi, Michael Robert and Finn, Chelsea and Fusai, Niccolo and others},
  booktitle = {Conference on Robot Learning (CoRL)},
  series    = {Proceedings of Machine Learning Research},
  volume    = {305},
  pages     = {17--40},
  year      = {2025}
}

@inproceedings{liang2022cap,
  title     = {{Code as Policies: Language Model Programs for Embodied Control}},
  author    = {Liang, Jacky and Huang, Wenlong and Xia, Fei and Xu, Peng and Hausman, Karol and Ichter, Brian and Florence, Pete and Zeng, Andy},
  booktitle = {IEEE International Conference on Robotics and Automation (ICRA)},
  pages     = {9493--9500},
  year      = {2023},
  doi       = {10.1109/ICRA48891.2023.10160591}
}

@article{starvla2026,
  title   = {{StarVLA: A Lego-like Codebase for Vision-Language-Action Model Developing}},
  author  = {{StarVLA Community}},
  journal = {arXiv preprint arXiv:2604.05014},
  year    = {2026}
}

@inproceedings{cadene2026lerobot,
  title     = {{LeRobot: An Open-Source Library for End-to-End Robot Learning}},
  author    = {Cadene, Remi and Alibert, Simon and Capuano, Francesco and Aractingi, Michel and Zouitine, Adil and Kooijmans, Pepijn and Choghari, Jade and Russi, Martino and Pascal, Caroline and Palma, Steven and others},
  booktitle = {International Conference on Learning Representations (ICLR)},
  year      = {2026}
}

@article{mittal2025isaaclab,
  title   = {{Isaac Lab: A GPU-Accelerated Simulation Framework for Multi-Modal Robot Learning}},
  author  = {{NVIDIA} and Mittal, Mayank and Roth, Pascal and Tigue, James and Richard, Antoine and Zhang, Octi and Du, Peter and Serrano-Mu{\~n}oz, Antonio and Yao, Xinjie and others},
  journal = {arXiv preprint arXiv:2511.04831},
  year    = {2025}
}

@inproceedings{todorov2012mujoco,
  title     = {{MuJoCo: A physics engine for model-based control}},
  author    = {Todorov, Emanuel and Erez, Tom and Tassa, Yuval},
  booktitle = {IEEE/RSJ International Conference on Intelligent Robots and Systems (IROS)},
  pages     = {5026--5033},
  year      = {2012},
  doi       = {10.1109/IROS.2012.6386109}
}

@inproceedings{tobin2017domain,
  title     = {{Domain Randomization for Transferring Deep Neural Networks from Simulation to the Real World}},
  author    = {Tobin, Josh and Fong, Rachel and Ray, Alex and Schneider, Jonas and Zaremba, Wojciech and Abbeel, Pieter},
  booktitle = {IEEE/RSJ International Conference on Intelligent Robots and Systems (IROS)},
  pages     = {23--30},
  year      = {2017},
  doi       = {10.1109/IROS.2017.8202133}
}

@inproceedings{downs2022gso,
  title     = {{Google Scanned Objects: A High-Quality Dataset of 3D Scanned Household Items}},
  author    = {Downs, Laura and Francis, Anthony and Koenig, Nate and Kinman, Brandon and Hickman, Ryan and Reymann, Krista and McHugh, Thomas B. and Vanhoucke, Vincent},
  booktitle = {IEEE International Conference on Robotics and Automation (ICRA)},
  pages     = {2553--2560},
  year      = {2022},
  doi       = {10.1109/ICRA46639.2022.9811809}
}

@inproceedings{chen2025robotwin2,
  title     = {{RoboTwin 2.0: A Scalable Data Generator and Benchmark with Strong Domain Randomization for Robust Bimanual Robotic Manipulation}},
  author    = {Chen, Tianxing and Chen, Zanxin and Chen, Baijun and Cai, Zijian and Liu, Yibin and Li, Zixuan and Liang, Qiwei and Lin, Xianliang and Ge, Yiheng and Gu, Zhenyu and others},
  booktitle = {International Conference on Machine Learning (ICML)},
  series    = {Proceedings of Machine Learning Research},
  volume    = {306},
  pages     = {13673--13699},
  year      = {2026}
}

@article{team2026worldfm,
  title   = {{InSpatio-WorldFM: An Open-Source Real-Time Generative Frame Model}},
  author  = {{InSpatio Team}},
  journal = {arXiv preprint arXiv:2603.11911},
  year    = {2026}
}

@article{sun2026intact,
  title   = {{INTACT: Isomorphic Intent-to-Action Learning for Search-Free World Models}},
  author  = {Sun, Junhan and Geng, Qizhao and Du, Jiawei and Xu, Haoyan and Wang, Yuchen and Liu, Mingzhe and Wang, Qiaozhi and Yang, Guangxin and Huang, Zengxiang and Luo, Haoyang and Chen, Jianjie and Zhang, Haifeng and Hong, Zhengdong and Wang, Jingjing and Zhu, Yuke and Feng, Yigui and Wang, Zhexiong and Dong, Fanrong and Zhao, Hao and Zhang, Guofeng},
  journal = {arXiv preprint arXiv:2607.26056},
  year    = {2026}
}

@article{sun2026sadl,
  title   = {{SADL: On the Demand-Supply Geometry of Representation Collapse}},
  author  = {Sun, Junhan and Feng, Yigui and Liu, Mingzhe and Xu, Haoyan and Ye, Lei and Han, Ziqi and Bai, Hanru and Zhang, Yanzhao and Zhao, Hao and Zhang, Guofeng},
  journal = {arXiv preprint arXiv:2611.21596},
  year    = {2026}
}

@article{team2026inspatioworld,
  title   = {{INSPATIO-WORLD: A Real-Time 4D World Simulator via Spatiotemporal Autoregressive Modeling}},
  author  = {{InSpatio Team}},
  journal = {arXiv preprint arXiv:2604.07209},
  year    = {2026}
}

@misc{inspatio2026topos,
  author       = {{InSpatio Team}},
  title        = {{Topos: Turning Every Space into an Interactive, Simulatable 3D World}},
  howpublished = {\url{https://www.inspatio.com/blog/introducing-topos}},
  year         = {2026},
  note         = {Blog post, June 18, 2026. Accessed: 2026-12-06}
}

@article{li2026querysplat,
  title   = {{QuerySplat: Decoupling Geometry and Appearance Representations in 3DGS Prediction}},
  author  = {Li, Yinglong and Shen, Donghui and Zhang, Xiaoyu and Ye, Zhichao and Wu, Hongyu and Hao, Aimin and Zhang, Guofeng and Liu, Haomin},
  journal = {arXiv preprint arXiv:2608.01186},
  year    = {2026}
}

@inproceedings{peng2017sim,
  title     = {{Sim-to-Real Transfer of Robotic Control with Dynamics Randomization}},
  author    = {Peng, Xue Bin and Andrychowicz, Marcin and Zaremba, Wojciech and Abbeel, Pieter},
  booktitle = {IEEE International Conference on Robotics and Automation (ICRA)},
  pages     = {3803--3810},
  year      = {2018},
  doi       = {10.1109/ICRA.2018.8460528}
}

@inproceedings{sadeghi2016cad2rl,
  title     = {{CAD2RL: Real Single-Image Flight without a Single Real Image}},
  author    = {Sadeghi, Fereshteh and Levine, Sergey},
  booktitle = {Robotics: Science and Systems (RSS)},
  year      = {2017},
  doi       = {10.15607/RSS.2017.XIII.034}
}

@article{openai2018learning,
  title   = {{Learning Dexterous In-Hand Manipulation}},
  author  = {{OpenAI} and Andrychowicz, Marcin and Baker, Bowen and Chociej, Maciek and Jozefowicz, Rafal and McGrew, Bob and Pachocki, Jakub and Petron, Arthur and others},
  journal = {The International Journal of Robotics Research},
  volume  = {39},
  number  = {1},
  pages   = {3--20},
  year    = {2020},
  doi     = {10.1177/0278364919887447}
}

@article{openai2019solving,
  title   = {{Solving Rubik's Cube with a Robot Hand}},
  author  = {{OpenAI} and Akkaya, Ilge and Andrychowicz, Marcin and Chociej, Maciek and Litwin, Mateusz and McGrew, Bob and Petron, Arthur and Paino, Alex and others},
  journal = {arXiv preprint arXiv:1910.07113},
  year    = {2019}
}

@inproceedings{torne2024reconciling,
  title     = {{Reconciling Reality through Simulation: A Real-to-Sim-to-Real Approach for Robust Manipulation}},
  author    = {{Torne Villasevil}, Marcel and Simeonov, Anthony and Li, Zechu and Chan, April and Chen, Tao and Gupta, Abhishek and Agrawal, Pulkit},
  booktitle = {Robotics: Science and Systems (RSS)},
  year      = {2024},
  doi       = {10.15607/RSS.2024.XX.015}
}

@inproceedings{chen2024urdformer,
  title     = {{URDFormer: A Pipeline for Constructing Articulated Simulation Environments from Real-World Images}},
  author    = {Chen, Qiuyu and Walsman, Aaron and Memmel, Marius and Mo, Kaichun and Fang, Alex and Fox, Dieter and Gupta, Abhishek},
  booktitle = {Robotics: Science and Systems (RSS)},
  year      = {2024},
  doi       = {10.15607/RSS.2024.XX.124}
}

@inproceedings{dai2024automated,
  title     = {{Automated Creation of Digital Cousins for Robust Policy Learning}},
  author    = {Dai, Tianyuan and Wong, Josiah and Jiang, Yunfan and Wang, Chen and Gokmen, Cem and Zhang, Ruohan and Wu, Jiajun and Fei-Fei, Li},
  booktitle = {Conference on Robot Learning (CoRL)},
  series    = {Proceedings of Machine Learning Research},
  volume    = {270},
  pages     = {4912--4943},
  year      = {2024}
}

@inproceedings{mandi2024real2code,
  title     = {{Real2Code: Reconstruct Articulated Objects via Code Generation}},
  author    = {Mandi, Zhao and Weng, Yijia and Bauer, Dominik and Song, Shuran},
  booktitle = {International Conference on Learning Representations (ICLR)},
  year      = {2025}
}

@article{li2024robogsim,
  title   = {{RoboGSim: A Real2Sim2Real Robotic Gaussian Splatting Simulator}},
  author  = {Li, Xinhai and Li, Jialin and Zhang, Ziheng and Zhang, Rui and Jia, Fan and Wang, Tiancai and Fan, Haoqiang and Tseng, Kuo-Kun and Wang, Ruiping},
  journal = {arXiv preprint arXiv:2411.11839},
  year    = {2024}
}

@inproceedings{qureshi2024splatsim,
  title     = {{SplatSim: Zero-Shot Sim2Real Transfer of RGB Manipulation Policies Using Gaussian Splatting}},
  author    = {Qureshi, Mohammad Nomaan and Garg, Sparsh and Yandun, Francisco and Held, David and Kantor, George and Silwal, Abhisesh},
  booktitle = {IEEE International Conference on Robotics and Automation (ICRA)},
  pages     = {6502--6509},
  year      = {2025},
  doi       = {10.1109/ICRA55743.2025.11128339}
}

@inproceedings{pfaff2025scalable,
  title     = {{Scalable Real2Sim: Physics-Aware Asset Generation Via Robotic Pick-and-Place Setups}},
  author    = {Pfaff, Nicholas and Fu, Evelyn and Binagia, Jeremy and Isola, Phillip and Tedrake, Russ},
  booktitle = {IEEE/RSJ International Conference on Intelligent Robots and Systems (IROS)},
  pages     = {6296--6303},
  year      = {2025},
  doi       = {10.1109/IROS60139.2025.11246653}
}

@inproceedings{abouchakra2025real,
  title     = {{Real-is-Sim: Bridging the Sim-to-Real Gap with a Dynamic Digital Twin}},
  author    = {Abou-Chakra, Jad and Sun, Lingfeng and Rana, Krishan and May, Brandon and Schmeckpeper, Karl and Suenderhauf, Niko and Minniti, Maria Vittoria and Herlant, Laura},
  booktitle = {IEEE International Conference on Robotics and Automation (ICRA)},
  pages     = {20542--20549},
  year      = {2026},
  doi       = {10.1109/ICRA57385.2026.11697400}
}

@article{han2025re3sim,
  title   = {{Re$^3$Sim: Generating High-Fidelity Simulation Data via 3D-Photorealistic Real-to-Sim for Robotic Manipulation}},
  author  = {Han, Xiaoshen and Yu, Junqiu and Liu, Minghuan and Chen, Yilun and Lyu, Xiaoyang and Tian, Yang and Wang, Bolun and Zhang, Weinan and Pang, Jiangmiao},
  journal = {arXiv preprint arXiv:2502.08645},
  year    = {2025}
}

@inproceedings{li2024evaluating,
  title     = {{Evaluating Real-World Robot Manipulation Policies in Simulation}},
  author    = {Li, Xuanlin and Hsu, Kyle and Gu, Jiayuan and Mees, Oier and Pertsch, Karl and Walke, Homer Rich and Fu, Chuyuan and Lunawat, Ishikaa and others},
  booktitle = {Conference on Robot Learning (CoRL)},
  series    = {Proceedings of Machine Learning Research},
  volume    = {270},
  pages     = {3705--3728},
  year      = {2024}
}

@inproceedings{yu2025real2render2real,
  title     = {{Real2Render2Real: Scaling Robot Data Without Dynamics Simulation or Robot Hardware}},
  author    = {Yu, Justin and Fu, Letian and Huang, Huang and El-Refai, Karim and Ambrus, Rares Andrei and Cheng, Richard and Irshad, Muhammad Zubair and Goldberg, Ken},
  booktitle = {Conference on Robot Learning (CoRL)},
  series    = {Proceedings of Machine Learning Research},
  volume    = {305},
  pages     = {547--577},
  year      = {2025}
}

@article{kerbl20233d,
  title   = {{3D Gaussian Splatting for Real-Time Radiance Field Rendering}},
  author  = {Kerbl, Bernhard and Kopanas, Georgios and Leimk{\"u}hler, Thomas and Drettakis, George},
  journal = {ACM Transactions on Graphics},
  volume  = {42},
  number  = {4},
  year    = {2023},
  doi     = {10.1145/3592433}
}

@inproceedings{deitke2023objaverse,
  title     = {{Objaverse-XL: A Universe of 10M+ 3D Objects}},
  author    = {Deitke, Matt and Liu, Ruoshi and Wallingford, Matthew and Ngo, Huong and Michel, Oscar and Kusupati, Aditya and Fan, Alan and Laforte, Christian and others},
  booktitle = {Advances in Neural Information Processing Systems (NeurIPS)},
  volume    = {36},
  pages     = {35799--35813},
  year      = {2023},
  doi       = {10.52202/075280-1554}
}

@inproceedings{xiang2024structured,
  title     = {{Structured 3D Latents for Scalable and Versatile 3D Generation}},
  author    = {Xiang, Jianfeng and Lv, Zelong and Xu, Sicheng and Deng, Yu and Wang, Ruicheng and Zhang, Bowen and Chen, Dong and Tong, Xin and Yang, Jiaolong},
  booktitle = {IEEE/CVF Conference on Computer Vision and Pattern Recognition (CVPR)},
  pages     = {21469--21480},
  year      = {2025},
  doi       = {10.1109/CVPR52734.2025.02000}
}

@article{zhao2025hunyuan3d,
  title   = {{Hunyuan3D 2.0: Scaling Diffusion Models for High Resolution Textured 3D Assets Generation}},
  author  = {Zhao, Zibo and Lai, Zeqiang and Lin, Qingxiang and Zhao, Yunfei and Liu, Haolin and Yang, Shuhui and Feng, Yifei and Yang, Mingxin and others},
  journal = {arXiv preprint arXiv:2501.12202},
  year    = {2025}
}

@article{calli2015benchmarking,
  title   = {{Benchmarking in Manipulation Research: Using the Yale-CMU-Berkeley Object and Model Set}},
  author  = {Calli, Berk and Walsman, Aaron and Singh, Arjun and Srinivasa, Siddhartha and Abbeel, Pieter and Dollar, Aaron M.},
  journal = {IEEE Robotics \& Automation Magazine},
  volume  = {22},
  number  = {3},
  pages   = {36--52},
  year    = {2015},
  doi     = {10.1109/MRA.2015.2448951}
}

@article{wang2025embodiedgen,
  title   = {{EmbodiedGen: Towards a Generative 3D World Engine for Embodied Intelligence}},
  author  = {Wang, Xinjie and Liu, Liu and Cao, Yu and Wu, Ruiqi and Qin, Wenkang and Wang, Dehui and Sui, Wei and Su, Zhizhong},
  journal = {arXiv preprint arXiv:2506.10600},
  year    = {2025}
}

@article{wang2026embodiedgen,
  title   = {{EmbodiedGen V2: An Agentic, Simulation-Ready 3D World Engine for Embodied AI}},
  author  = {Wang, Xinjie and Liu, Liu and Ding, Taojun and Choi, Andrew and Huang, Chaodong and Zhao, Mengao and Li, Ziang and Jiang, Jackson and others},
  journal = {arXiv preprint arXiv:2607.07459},
  year    = {2026}
}

@inproceedings{tao2024maniskill3,
  title     = {{Demonstrating GPU Parallelized Robot Simulation and Rendering for Generalizable Embodied AI with ManiSkill3}},
  author    = {Tao, Stone and Xiang, Fanbo and Shukla, Arth and Qin, Yuzhe and Hinrichsen, Xander and Yuan, Xiaodi and Bao, Chen and Lin, Xinsong and others},
  booktitle = {Robotics: Science and Systems (RSS)},
  year      = {2025},
  doi       = {10.15607/RSS.2025.XXI.021}
}

@inproceedings{mu2025robotwin,
  title     = {{RoboTwin: Dual-Arm Robot Benchmark with Generative Digital Twins}},
  author    = {Mu, Yao and Chen, Tianxing and Chen, Zanxin and Peng, Shijia and Lan, Zhiqian and Gao, Zeyu and Liang, Zhixuan and Yu, Qiaojun and others},
  booktitle = {IEEE/CVF Conference on Computer Vision and Pattern Recognition (CVPR)},
  pages     = {27649--27660},
  year      = {2025},
  doi       = {10.1109/CVPR52734.2025.02575}
}

@inproceedings{wang2023robogen,
  title     = {{RoboGen: Towards Unleashing Infinite Data for Automated Robot Learning via Generative Simulation}},
  author    = {Wang, Yufei and Xian, Zhou and Chen, Feng and Wang, Tsun-Hsuan and Wang, Yian and Fragkiadaki, Katerina and Erickson, Zackory and Held, David and Gan, Chuang},
  booktitle = {International Conference on Machine Learning (ICML)},
  series    = {Proceedings of Machine Learning Research},
  volume    = {235},
  pages     = {51936--51983},
  year      = {2024}
}

@inproceedings{wang2023gensim,
  title     = {{GenSim: Generating Robotic Simulation Tasks via Large Language Models}},
  author    = {Wang, Lirui and Ling, Yiyang and Yuan, Zhecheng and Shridhar, Mohit and Bao, Chen and Qin, Yuzhe and Wang, Bailin and Xu, Huazhe and Wang, Xiaolong},
  booktitle = {International Conference on Learning Representations (ICLR)},
  year      = {2024}
}

@inproceedings{hua2024gensim2,
  title     = {{GenSim2: Scaling Robot Data Generation with Multi-modal and Reasoning LLMs}},
  author    = {Hua, Pu and Liu, Minghuan and Macaluso, Annabella and Lin, Yunfeng and Zhang, Weinan and Xu, Huazhe and Wang, Lirui},
  booktitle = {Conference on Robot Learning (CoRL)},
  series    = {Proceedings of Machine Learning Research},
  volume    = {270},
  pages     = {5030--5066},
  year      = {2024}
}

@inproceedings{yang2023holodeck,
  title     = {{Holodeck: Language Guided Generation of 3D Embodied AI Environments}},
  author    = {Yang, Yue and Sun, Fan-Yun and Weihs, Luca and VanderBilt, Eli and Herrasti, Alvaro and Han, Winson and Wu, Jiajun and Haber, Nick and others},
  booktitle = {IEEE/CVF Conference on Computer Vision and Pattern Recognition (CVPR)},
  pages     = {16277--16287},
  year      = {2024},
  doi       = {10.1109/CVPR52733.2024.01536}
}

@inproceedings{katara2023gen2sim,
  title     = {{Gen2Sim: Scaling up Robot Learning in Simulation with Generative Models}},
  author    = {Katara, Pushkal and Xian, Zhou and Fragkiadaki, Katerina},
  booktitle = {IEEE International Conference on Robotics and Automation (ICRA)},
  pages     = {6672--6679},
  year      = {2024},
  doi       = {10.1109/ICRA57147.2024.10610566}
}

@inproceedings{ma2023eureka,
  title     = {{Eureka: Human-Level Reward Design via Coding Large Language Models}},
  author    = {Ma, Yecheng Jason and Liang, William and Wang, Guanzhi and Huang, De-An and Bastani, Osbert and Jayaraman, Dinesh and Zhu, Yuke and Fan, Linxi and Anandkumar, Anima},
  booktitle = {International Conference on Learning Representations (ICLR)},
  year      = {2024}
}

@inproceedings{yang2023learning,
  title     = {{Learning Interactive Real-World Simulators}},
  author    = {Yang, Sherry and Du, Yilun and Ghasemipour, Kamyar and Tompson, Jonathan and Kaelbling, Leslie and Schuurmans, Dale and Abbeel, Pieter},
  booktitle = {International Conference on Learning Representations (ICLR)},
  year      = {2024}
}

@article{nvidia2025cosmos,
  title   = {{Cosmos World Foundation Model Platform for Physical AI}},
  author  = {{NVIDIA} and Agarwal, Niket and Ali, Arslan and Bala, Maciej and Balaji, Yogesh and Barker, Erik and Cai, Tiffany and Chattopadhyay, Prithvijit and others},
  journal = {arXiv preprint arXiv:2501.03575},
  year    = {2025}
}

@inproceedings{jang2025dreamgen,
  title     = {{DreamGen: Unlocking Generalization in Robot Learning through Video World Models}},
  author    = {Jang, Joel and Ye, Seonghyeon and Lin, Zongyu and Xiang, Jiannan and Bjorck, Johan and Fang, Yu and Hu, Fengyuan and Huang, Spencer and others},
  booktitle = {Conference on Robot Learning (CoRL)},
  series    = {Proceedings of Machine Learning Research},
  volume    = {305},
  pages     = {5170--5194},
  year      = {2025}
}

@inproceedings{zhao2023learning,
  title     = {{Learning Fine-Grained Bimanual Manipulation with Low-Cost Hardware}},
  author    = {Tony Z. Zhao and Vikash Kumar and Sergey Levine and Chelsea Finn},
  booktitle = {Robotics: Science and Systems (RSS)},
  year      = {2023},
  doi       = {10.15607/RSS.2023.XIX.016}
}

@article{chi2023diffusion,
  title   = {{Diffusion Policy: Visuomotor Policy Learning via Action Diffusion}},
  author  = {Cheng Chi and Zhenjia Xu and Siyuan Feng and Eric Cousineau and Yilun Du and Benjamin Burchfiel and Russ Tedrake and Shuran Song},
  journal = {The International Journal of Robotics Research},
  volume  = {44},
  number  = {10--11},
  pages   = {1684--1704},
  year    = {2025},
  doi     = {10.1177/02783649241273668}
}

@inproceedings{ross2010reduction,
  title     = {{A Reduction of Imitation Learning and Structured Prediction to No-Regret Online Learning}},
  author    = {Stephane Ross and Geoffrey J. Gordon and J. Andrew Bagnell},
  booktitle = {International Conference on Artificial Intelligence and Statistics (AISTATS)},
  series    = {Proceedings of Machine Learning Research},
  volume    = {15},
  pages     = {627--635},
  year      = {2011}
}

@inproceedings{black2025real,
  title     = {{Real-Time Execution of Action Chunking Flow Policies}},
  author    = {Kevin Black and Manuel Y. Galliker and Sergey Levine},
  booktitle = {Advances in Neural Information Processing Systems (NeurIPS)},
  volume    = {38},
  pages     = {37596--37620},
  year      = {2025},
  doi       = {10.52202/085713-1122}
}

@inproceedings{lin2024data,
  title     = {{Data Scaling Laws in Imitation Learning for Robotic Manipulation}},
  author    = {Fanqi Lin and Yingdong Hu and Pingyue Sheng and Chuan Wen and Jiacheng You and Yang Gao},
  booktitle = {International Conference on Learning Representations (ICLR)},
  year      = {2025}
}

@inproceedings{kareer2024egomimic,
  title     = {{EgoMimic: Scaling Imitation Learning via Egocentric Video}},
  author    = {Kareer, Simar and Patel, Dhruv and Punamiya, Ryan and Mathur, Pranay and Cheng, Shuo and Wang, Chen and Hoffman, Judy and Xu, Danfei},
  booktitle = {IEEE International Conference on Robotics and Automation (ICRA)},
  pages     = {13226--13233},
  year      = {2025},
  doi       = {10.1109/ICRA55743.2025.11127989}
}

@inproceedings{hoque2025egodex,
  title     = {{EgoDex: Learning Dexterous Manipulation from Large-Scale Egocentric Video}},
  author    = {Hoque, Ryan and Huang, Peide and Yoon, David J. and Sivapurapu, Mouli and Zhang, Jian},
  booktitle = {International Conference on Learning Representations (ICLR)},
  year      = {2026}
}

@inproceedings{brohan2023rt,
  title     = {{RT-2: Vision-Language-Action Models Transfer Web Knowledge to Robotic Control}},
  author    = {Brianna Zitkovich and Tianhe Yu and Sichun Xu and Peng Xu and Ted Xiao and Fei Xia and Jialin Wu and Paul Wohlhart and Stefan Welker and Ayzaan Wahid and others},
  booktitle = {Conference on Robot Learning (CoRL)},
  series    = {Proceedings of Machine Learning Research},
  volume    = {229},
  pages     = {2165--2183},
  year      = {2023}
}

@inproceedings{collaboration2023open,
  title     = {{Open X-Embodiment: Robotic Learning Datasets and RT-X Models}},
  author    = {{Open X-Embodiment Collaboration} and Abby O'Neill and Abdul Rehman and Abhiram Maddukuri and Abhishek Gupta and Abhishek Padalkar and Abraham Lee and Acorn Pooley and Agrim Gupta and Ajay Mandlekar and others},
  booktitle = {IEEE International Conference on Robotics and Automation (ICRA)},
  pages     = {6892--6903},
  year      = {2024},
  doi       = {10.1109/ICRA57147.2024.10611477}
}

@inproceedings{team2024octo,
  title     = {{Octo: An Open-Source Generalist Robot Policy}},
  author    = {{Octo Model Team} and Dibya Ghosh and Homer Walke and Karl Pertsch and Kevin Black and Oier Mees and Sudeep Dasari and Joey Hejna and Tobias Kreiman and Charles Xu and others},
  booktitle = {Robotics: Science and Systems (RSS)},
  year      = {2024},
  doi       = {10.15607/RSS.2024.XX.090}
}

@inproceedings{kim2024openvla,
  title     = {{OpenVLA: An Open-Source Vision-Language-Action Model}},
  author    = {Moo Jin Kim and Karl Pertsch and Siddharth Karamcheti and Ted Xiao and Ashwin Balakrishna and Suraj Nair and Rafael Rafailov and Ethan P. Foster and Pannag R. Sanketi and Quan Vuong and others},
  booktitle = {Conference on Robot Learning (CoRL)},
  series    = {Proceedings of Machine Learning Research},
  volume    = {270},
  pages     = {2679--2713},
  year      = {2024}
}

@inproceedings{black2024pi0,
  title     = {{$\pi_0$: A Vision-Language-Action Flow Model for General Robot Control}},
  author    = {Kevin Black and Noah Brown and Danny Driess and Adnan Esmail and Michael Equi and Chelsea Finn and Niccolo Fusai and Lachy Groom and Karol Hausman and Brian Ichter and others},
  booktitle = {Robotics: Science and Systems (RSS)},
  year      = {2025},
  doi       = {10.15607/RSS.2025.XXI.010}
}

@article{nvidia2025gr00t,
  title   = {{GR00T N1: An Open Foundation Model for Generalist Humanoid Robots}},
  author  = {{NVIDIA} and Johan Bjorck and Fernando Casta{\~n}eda and Nikita Cherniadev and Xingye Da and Runyu Ding and others},
  journal = {arXiv preprint arXiv:2503.14734},
  year    = {2025}
}

@inproceedings{zhai2023sigmoid,
  title     = {{Sigmoid Loss for Language Image Pre-Training}},
  author    = {Xiaohua Zhai and Basil Mustafa and Alexander Kolesnikov and Lucas Beyer},
  booktitle = {IEEE/CVF International Conference on Computer Vision (ICCV)},
  pages     = {11941--11952},
  year      = {2023},
  doi       = {10.1109/ICCV51070.2023.01100}
}

@inproceedings{khazatsky2024droid,
  title     = {{DROID: A Large-Scale In-The-Wild Robot Manipulation Dataset}},
  author    = {Alexander Khazatsky and Karl Pertsch and Suraj Nair and Ashwin Balakrishna and Sudeep Dasari and Siddharth Karamcheti and Soroush Nasiriany and Mohan Kumar Srirama and Lawrence Yunliang Chen and Kirsty Ellis and others},
  booktitle = {Robotics: Science and Systems (RSS)},
  year      = {2024},
  doi       = {10.15607/RSS.2024.XX.120}
}

@inproceedings{mandlekar2023mimicgen,
  title     = {{MimicGen: A Data Generation System for Scalable Robot Learning using Human Demonstrations}},
  author    = {Ajay Mandlekar and Soroush Nasiriany and Bowen Wen and Iretiayo Akinola and Yashraj Narang and Linxi Fan and Yuke Zhu and Dieter Fox},
  booktitle = {Conference on Robot Learning (CoRL)},
  series    = {Proceedings of Machine Learning Research},
  volume    = {229},
  pages     = {1820--1864},
  year      = {2023}
}

@inproceedings{jiang2024dexmimicgen,
  title     = {{DexMimicGen: Automated Data Generation for Bimanual Dexterous Manipulation via Imitation Learning}},
  author    = {Zhenyu Jiang and Yuqi Xie and Kevin Lin and Zhenjia Xu and Weikang Wan and Ajay Mandlekar and Linxi Fan and Yuke Zhu},
  booktitle = {IEEE International Conference on Robotics and Automation (ICRA)},
  pages     = {16923--16930},
  year      = {2025},
  doi       = {10.1109/ICRA55743.2025.11127809}
}

@inproceedings{garrett2024skillmimicgen,
  title     = {{SkillMimicGen: Automated Demonstration Generation for Efficient Skill Learning and Deployment}},
  author    = {Caelan Garrett and Ajay Mandlekar and Bowen Wen and Dieter Fox},
  booktitle = {Conference on Robot Learning (CoRL)},
  series    = {Proceedings of Machine Learning Research},
  volume    = {270},
  pages     = {2750--2790},
  year      = {2024}
}

@inproceedings{maddukuri2025sim,
  title     = {{Sim-and-Real Co-Training: A Simple Recipe for Vision-Based Robotic Manipulation}},
  author    = {Abhiram Maddukuri and Zhenyu Jiang and Lawrence Yunliang Chen and Soroush Nasiriany and Yuqi Xie and Yu Fang and Wenqi Huang and Zu Wang and Zhenjia Xu and Nikita Chernyadev and others},
  booktitle = {Robotics: Science and Systems (RSS)},
  year      = {2025},
  doi       = {10.15607/RSS.2025.XXI.109}
}

@inproceedings{deng2025graspvla,
  title     = {{GraspVLA: a Grasping Foundation Model Pre-trained on Billion-scale Synthetic Action Data}},
  author    = {Shengliang Deng and Mi Yan and Songlin Wei and Haixin Ma and Yuxin Yang and Jiayi Chen and Zhiqi Zhang and Taoyu Yang and Xuheng Zhang and Heming Cui and Zhizheng Zhang and He Wang},
  booktitle = {Conference on Robot Learning (CoRL)},
  series    = {Proceedings of Machine Learning Research},
  volume    = {305},
  pages     = {1004--1029},
  year      = {2025}
}

@inproceedings{tian2025interndata,
  title     = {{InternData-A1: Pioneering High-Fidelity Synthetic Data for Pre-training Generalist Policy}},
  author    = {Tian, Yang and Yang, Yuyin and Xie, Yiman and Cai, Zetao and Shi, Xu and Gao, Ning and Liu, Hangxu and Jiang, Xuekun and Qiu, Zherui and Yuan, Feng and Li, Yaping and Wang, Ping and Cai, Junhao and Zeng, Jia and Dong, Hao and Pang, Jiangmiao},
  booktitle = {IEEE/CVF Conference on Computer Vision and Pattern Recognition (CVPR)},
  pages     = {976--985},
  year      = {2026}
}

@inproceedings{huang2023voxposer,
  title     = {{VoxPoser: Composable 3D Value Maps for Robotic Manipulation with Language Models}},
  author    = {Wenlong Huang and Chen Wang and Ruohan Zhang and Yunzhu Li and Jiajun Wu and Li Fei-Fei},
  booktitle = {Conference on Robot Learning (CoRL)},
  series    = {Proceedings of Machine Learning Research},
  volume    = {229},
  pages     = {540--562},
  year      = {2023}
}

@inproceedings{huang2024rekep,
  title     = {{ReKep: Spatio-Temporal Reasoning of Relational Keypoint Constraints for Robotic Manipulation}},
  author    = {Wenlong Huang and Chen Wang and Yunzhu Li and Ruohan Zhang and Li Fei-Fei},
  booktitle = {Conference on Robot Learning (CoRL)},
  series    = {Proceedings of Machine Learning Research},
  volume    = {270},
  pages     = {4573--4602},
  year      = {2024}
}

@inproceedings{chi2024universal,
  title     = {{Universal Manipulation Interface: In-The-Wild Robot Teaching Without In-The-Wild Robots}},
  author    = {Cheng Chi and Zhenjia Xu and Chuer Pan and Eric Cousineau and Benjamin Burchfiel and Siyuan Feng and Russ Tedrake and Shuran Song},
  booktitle = {Robotics: Science and Systems (RSS)},
  year      = {2024},
  doi       = {10.15607/RSS.2024.XX.045}
}

@inproceedings{agarwal2021deep,
  title     = {{Deep Reinforcement Learning at the Edge of the Statistical Precipice}},
  author    = {Rishabh Agarwal and Max Schwarzer and Pablo Samuel Castro and Aaron Courville and Marc G. Bellemare},
  booktitle = {Advances in Neural Information Processing Systems (NeurIPS)},
  volume    = {34},
  year      = {2021}
}

@article{team2025careful,
  title   = {{A Careful Examination of Large Behavior Models for Multitask Dexterous Manipulation}},
  author  = {{TRI LBM Team} and Jose Barreiros and Andrew Beaulieu and Aditya Bhat and Rick Cory and Eric Cousineau and Hongkai Dai and Ching-Hsin Fang and Kunimatsu Hashimoto and Muhammad Zubair Irshad and others},
  journal = {arXiv preprint arXiv:2507.05331},
  year    = {2025}
}

@inproceedings{atreya2025roboarena,
  title     = {{RoboArena: Distributed Real-World Evaluation of Generalist Robot Policies}},
  author    = {Pranav Atreya and Karl Pertsch and Tony Lee and Moo Jin Kim and Arhan Jain and Artur Kuramshin and Cyrus Neary and Edward S. Hu and Kanav Arora and Kirsty Ellis and others},
  booktitle = {Conference on Robot Learning (CoRL)},
  series    = {Proceedings of Machine Learning Research},
  volume    = {305},
  pages     = {336--364},
  year      = {2025}
}

@article{nvidia2025cosmostransfer,
  title   = {{Cosmos-Transfer1: Conditional World Generation with Adaptive Multimodal Control}},
  author  = {{NVIDIA} and Abu Alhaija, Hassan and Alvarez, Jose and Bala, Maciej and Cai, Tiffany and Cao, Tianshi and Cha, Liz and Chen, Joshua and Chen, Mike and others},
  journal = {arXiv preprint arXiv:2503.14492},
  year    = {2025}
}

@misc{qwen4,
  author       = {{Qwen Team}},
  title        = {{Qwen4-Max: Your New Teammate Has Arrived}},
  howpublished = {\url{https://qwen.ai/blog?id=qwen4-max}},
  month        = nov,
  year         = {2026}
}

@inproceedings{kim2025pyroki,
  title     = {{PyRoki: A Modular Toolkit for Robot Kinematic Optimization}},
  author    = {Kim, Chung Min and Yi, Brent and Choi, Hongsuk and Ma, Yi and Goldberg, Ken and Kanazawa, Angjoo},
  booktitle = {IEEE/RSJ International Conference on Intelligent Robots and Systems (IROS)},
  pages     = {1312--1319},
  year      = {2025},
  doi       = {10.1109/IROS60139.2025.11246651}
}

@article{zhuang1994simultaneous,
  title   = {{Simultaneous robot/world and tool/flange calibration by solving homogeneous transformation equations of the form $AX=YB$}},
  author  = {Zhuang, Hanqi and Roth, Zvi S. and Sudhakar, R.},
  journal = {IEEE Transactions on Robotics and Automation},
  volume  = {10},
  number  = {4},
  pages   = {549--554},
  year    = {1994},
  doi     = {10.1109/70.313105}
}

@article{shah2013solving,
  title   = {{Solving the Robot-World/Hand-Eye Calibration Problem Using the Kronecker Product}},
  author  = {Shah, Mili},
  journal = {Journal of Mechanisms and Robotics},
  volume  = {5},
  number  = {3},
  pages   = {031007},
  year    = {2013},
  doi     = {10.1115/1.4024473}
}

@article{garrido2014automatic,
  title   = {{Automatic generation and detection of highly reliable fiducial markers under occlusion}},
  author  = {Garrido-Jurado, S. and Mu{\~n}oz-Salinas, R. and Madrid-Cuevas, F. J. and Mar{\'\i}n-Jim{\'e}nez, M. J.},
  journal = {Pattern Recognition},
  volume  = {47},
  number  = {6},
  pages   = {2280--2292},
  year    = {2014},
  doi     = {10.1016/j.patcog.2014.01.005}
}

@article{macenski2022robot,
  title   = {{Robot Operating System 2: Design, architecture, and uses in the wild}},
  author  = {Macenski, Steven and Foote, Tully and Gerkey, Brian and Lalancette, Chris and Woodall, William},
  journal = {Science Robotics},
  volume  = {7},
  number  = {66},
  pages   = {eabm6074},
  year    = {2022},
  doi     = {10.1126/scirobotics.abm6074}
}

@inproceedings{he2016resnet,
  title     = {{Deep Residual Learning for Image Recognition}},
  author    = {He, Kaiming and Zhang, Xiangyu and Ren, Shaoqing and Sun, Jian},
  booktitle = {IEEE Conference on Computer Vision and Pattern Recognition (CVPR)},
  pages     = {770--778},
  year      = {2016},
  doi       = {10.1109/CVPR.2016.90}
}

@article{balestriero2025lejepa,
  title   = {{LeJEPA: Provable and Scalable Self-Supervised Learning Without the Heuristics}},
  author  = {Balestriero, Randall and LeCun, Yann},
  journal = {arXiv preprint arXiv:2511.08544},
  year    = {2025}
}

@inproceedings{xu2021fourier,
  title     = {{A Fourier-Based Framework for Domain Generalization}},
  author    = {Xu, Qinwei and Zhang, Ruipeng and Zhang, Ya and Wang, Yanfeng and Tian, Qi},
  booktitle = {IEEE/CVF Conference on Computer Vision and Pattern Recognition (CVPR)},
  pages     = {14378--14387},
  year      = {2021},
  doi       = {10.1109/CVPR46437.2021.01415}
}
}

\clearpage
\appendix
\section{Calibration Details}\label{app:calib}

\definecolor{brdA}{HTML}{2F6DB5}\definecolor{brdB}{HTML}{D9762B}\definecolor{brdC}{HTML}{2E9467}\definecolor{brdD}{HTML}{8A55B0}\definecolor{camc}{HTML}{0F8C9A}
\begin{figure}[!ht]
\centering
\tikzset{
  lab/.style={font=\sffamily\scriptsize, fill=white, fill opacity=0.92, text opacity=1, rounded corners=1.5pt, inner sep=1.8pt},
  btag/.style={circle, font=\sffamily\bfseries\scriptsize, text=white, fill=#1, draw=white, line width=0.6pt, inner sep=0pt, minimum size=10pt},
  halo/.style={white, line width=1.7pt, line cap=round},
  lead/.style={black!80, line width=0.55pt, line cap=round},
  tip/.style={circle, fill=camc, draw=white, line width=0.6pt, inner sep=0pt, minimum size=4.2pt}}
\begin{subfigure}[b]{0.497\linewidth}
\centering
\begin{tikzpicture}
\begin{scope}
\clip[rounded corners=4pt] (0,0) rectangle (\linewidth,0.96818\linewidth);
\node[anchor=south west, inner sep=0] (img) at (0,0) {\includegraphics[width=\linewidth]{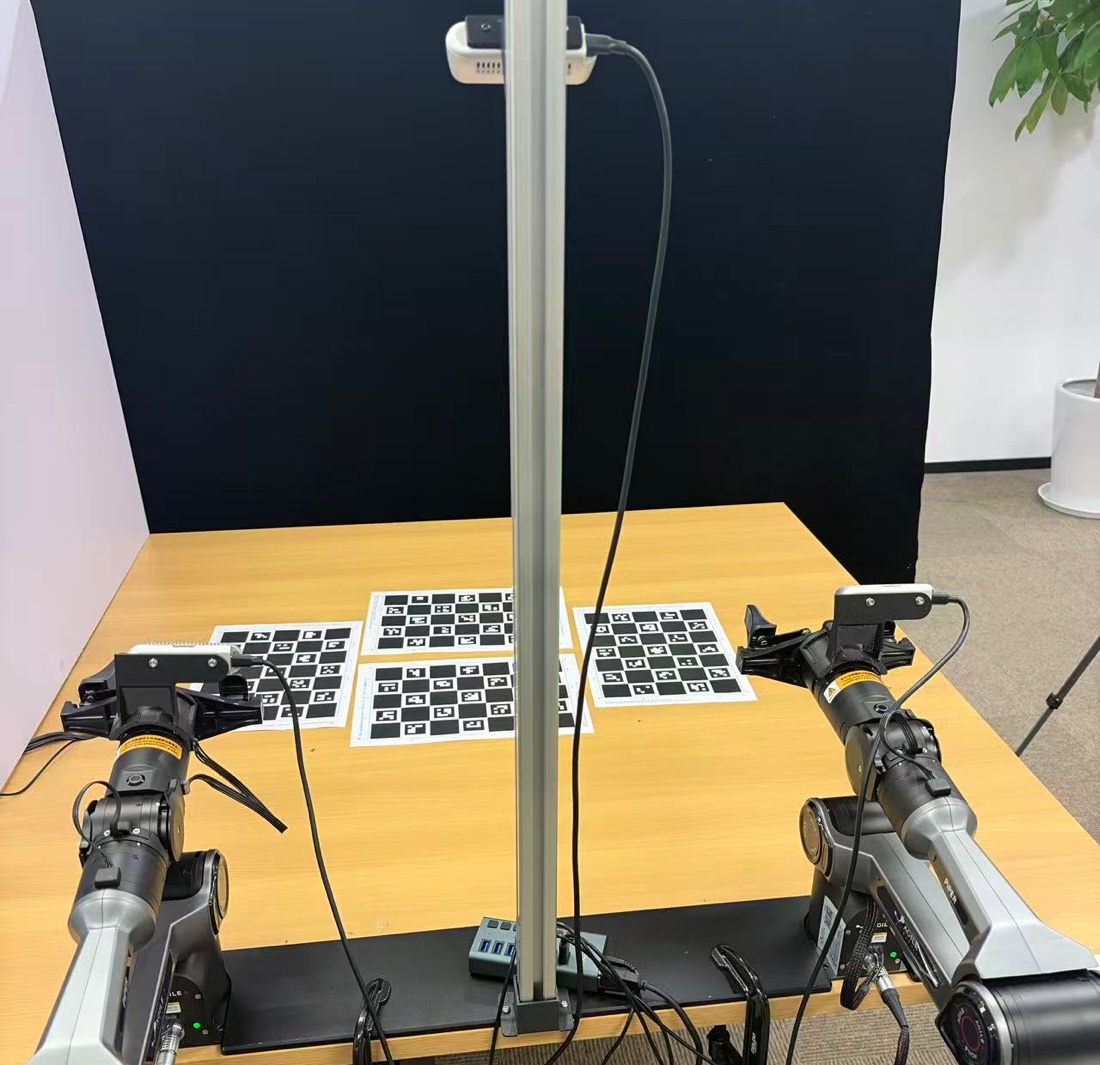}};
\end{scope}
\begin{scope}[x={(img.south east)}, y={(img.north west)}]
  \draw[halo] (0.470,0.952) -- (0.300,0.885); \draw[lead] (0.470,0.952) -- (0.300,0.885); \node[tip] at (0.470,0.952) {}; \node[lab, anchor=east] at (0.300,0.885) {Head camera};
  \draw[halo] (0.160,0.385) -- (0.050,0.560); \draw[lead] (0.160,0.385) -- (0.050,0.560); \node[tip] at (0.160,0.385) {}; \node[lab, anchor=south west] at (0.020,0.560) {Left wrist camera};
  \draw[halo] (0.805,0.440) -- (0.940,0.600); \draw[lead] (0.805,0.440) -- (0.940,0.600); \node[tip] at (0.805,0.440) {}; \node[lab, anchor=south east] at (0.975,0.600) {Right wrist camera};
  \node[btag=brdD] at (0.262,0.365) {D};
  \node[btag=brdA] at (0.375,0.339) {A};
  \node[btag=brdC] at (0.390,0.418) {C};
  \node[btag=brdB] at (0.605,0.387) {B};
  \node[lab, anchor=south west] at (0.018,0.018) {Left arm};
  \node[lab, anchor=south east] at (0.982,0.018) {Right arm};
\end{scope}
\end{tikzpicture}
\caption{Workcell during calibration}
\end{subfigure}\hfill
\begin{subfigure}[b]{0.483\linewidth}
\centering
\begin{tikzpicture}[x=7.55cm, y=7.55cm, font=\sffamily\scriptsize]
  \fill[black!2, rounded corners=4pt] (-0.47,-0.155) rectangle (0.47,0.865);
  \begin{scope}
  \clip (-0.47,-0.155) rectangle (0.47,0.865);
  \draw[black!9, line width=0.3pt, step=0.1] (-0.5,-0.2) grid (0.5,0.9);
  \end{scope}
  \draw[black!22, line width=0.4pt, rounded corners=4pt] (-0.47,-0.155) rectangle (0.47,0.865);
  \foreach \p/\bx/\by/\name/\rot/\hx/\hy in {1/0.014/0.512/A/90/0.126/0.09, 2/0.268/0.604/B/0/0.09/0.126, 3/0.016/0.725/C/90/0.126/0.09, 4/-0.245/0.616/D/0/0.09/0.126}{
    \node[inner sep=0, rotate=\rot] at (\bx,\by) {\includegraphics[page=\p, trim=42.5 63.89 42.53 63.75, clip, width=1.359cm, height=1.9026cm]{figures/calib/charuco_boards.pdf}};
    \draw[brd\name, line width=0.9pt] (\bx-\hx,\by-\hy) rectangle (\bx+\hx,\by+\hy);
    \node[btag=brd\name] at (\bx,\by) {\name};
  }
  \fill[black!72] (-0.302,0) circle (0.027);
  \fill[black!72] (0.302,0) circle (0.027);
  \node[anchor=north, inner sep=1.5pt] at (-0.302,-0.032) {Left arm base};
  \node[anchor=north, inner sep=1.5pt] at (0.302,-0.032) {Right arm base};
  \draw[black!50, line width=0.4pt, <->, >=stealth] (-0.302,-0.118) -- (0.302,-0.118) node[midway, fill=black!2, inner sep=1.2pt] {604~mm};
  \draw[->, >=stealth, black!65, line width=0.5pt] (0,0) -- (0.10,0) node[right, inner sep=1pt] {$x$};
  \draw[->, >=stealth, black!65, line width=0.5pt] (0,0) -- (0,0.10) node[above, inner sep=1pt] {$y$};
  \node[tip] at (-0.025,-0.002) {};
  \node[anchor=south east, align=right, inner sep=1pt] at (-0.035,0.012) {Head camera\\[-1.5pt]\textcolor{black!60}{0.72~m above}};
  \draw[black!65, line width=0.6pt] (0.31,0.805) -- (0.41,0.805) node[midway, above, inner sep=1.5pt] {10~cm};
\end{tikzpicture}
\caption{Top view in the station frame, to scale}
\end{subfigure}
\caption{\textbf{Calibration setup of the reference workcell.} (a) Photograph during calibration: four printed ChArUco boards (A--D) on the table, the head camera on the pillar, and a D435 on each wrist. (b) The calibrated board centers, arm bases, and head camera in the station frame, drawn to scale with the printed board patterns (A and C with their long side along the table edge, B and D across it); the origin lies midway between the arm bases.}
\label{fig:calib_setup}
\end{figure}

\begin{table}[htbp]
\centering
\small
\caption{\textbf{Calibration acceptance limits.}}
\label{tab:calib_limits}
\begin{tabular*}{\linewidth}{@{\extracolsep{\fill}}lll}
\toprule
Check & Warning & Failure \\
\midrule
Head-camera reprojection RMS (held-out stops) & $>1$~px & $>3$~px \\
Wrist-chain 3D error, median (held-out stops) & $>5$~mm & $>15$~mm \\
Hand-eye deviation from the nominal camera mount & $>8$~mm or $>4^\circ$ & -- \\
Base separation; base height difference & $\pm10$~mm; $\pm5$~mm & -- \\
Base tilt; relative base yaw & $>1^\circ$; $\pm1^\circ$ & -- \\
Board shift between captures (head camera, all splits) & -- & $>1$~px \\
\bottomrule
\end{tabular*}
\end{table}

The capture uses four printed ChArUco boards ($252\times180$~mm, 36~mm squares; Fig.~\ref{fig:calib_setup}).
Each arm visits 60 planned stops (15 per board), split in advance into 45 fitting and 15 held-out stops.
At every stop the arm is given up to 3~s to come to rest, and each of the three cameras then takes six frames while the control loop keeps checking the arm; the capture is kept only if the arm stayed still (joint peak-to-peak at most $0.1^\circ$) and is otherwise retaken once it rests, for up to five attempts in total.
The solve uses the head camera and the wrist camera of the moving arm, and each board corner is the per-coordinate median of its detections over the frames, kept if at least half of the frames saw it.
Motion runs at 10\% of nominal speed with targets streamed at 100~Hz and at most $0.5^\circ$ between consecutive targets, and the guard stops and holds the arm if feedback is older than 0.1~s, the arm lags its target by more than $3^\circ$, leaves the planned path by more than $2^\circ$, or the parked arm moves by more than $0.5^\circ$.
For a board corner $\mathbf{x}_j$ observed at pixel $\mathbf{u}_{ij}$ by camera $c$ in view $i$, the camera pose is $\mathbf{T}_{WF}$ for the head camera and $\mathbf{T}_{WB_a}\mathbf{F}_a(\mathbf{q}_i)\mathbf{T}_{E_aC_a}$ for the wrist camera of arm $a$, where $\mathbf{F}_a$ is the vendor forward kinematics evaluated at the measured joint angles.
The unknowns $\bm{\phi}$ minimize a robust reprojection error over the fitting views $\mathcal{F}$,
\begin{equation}
\min_{\bm{\phi}}\sum_{(i,j)\in\mathcal{F}}\rho_\delta\!\left(\bigl\|\mathbf{u}_{ij}-\Pi\bigl(\mathbf{K}_c,\mathbf{T}_{Wc}(\mathbf{q}_i)^{-1}\mathbf{T}_{WP_b}\mathbf{x}_j\bigr)\bigr\|\right),
\label{eq:calib}
\end{equation}
with the Huber loss $\rho_\delta$ ($\delta=3$~px).
The head camera and each arm are solved in turn: the head-camera and board poses start from planar homographies, and each arm's base pose and hand-eye transform start from a closed-form solution of $\mathbf{A}_i=\mathbf{Z}\mathbf{B}_i\mathbf{X}$~\citep{zhuang1994simultaneous,shah2013solving}; each block is then refined with Eq.~\eqref{eq:calib} by Levenberg--Marquardt.
Joint-offset models are fitted by five-fold cross-validation for diagnosis only and never written back to the robot model; their values are not stable across data subsets.

\begin{table}[htbp]
\centering
\small
\caption{\textbf{Calibration results on the reference station.} Errors are measured on the held-out stops of the 60-stop tour of each arm.}
\label{tab:calib_results}
\begin{tabular*}{\linewidth}{@{\extracolsep{\fill}}llc}
\toprule
Quantity & Camera / arm & Real station \\
\midrule
\multirow{3}{*}{Held-out reprojection RMS (px)} & Head camera & 0.39 \\
 & Left wrist & 8.53 \\
 & Right wrist & 7.76 \\
\midrule
\multirow{2}{*}{Held-out wrist-chain error, median (max) (mm)} & Left arm & 5.85 (11.45) \\
 & Right arm & 6.24 (13.57) \\
\midrule
Physical review within limits & -- & 7 / 9 \\
\bottomrule
\end{tabular*}
\end{table}

On the reference station, both arms completed all 120 planned stops (2,160 images, with 39 automatic re-captures because an arm had not yet come to rest), and the physical review kept 7 of 9 checks within limits.
The two exceptions are the base height difference (12.9~mm against $\pm5$~mm), which varies between $-5$ and $+13$~mm across data subsets and models and is therefore not resolved, and the relative base yaw ($-1.30^\circ$ against $\pm1^\circ$), which stays between $-0.7^\circ$ and $-1.3^\circ$ across subsets and reflects a mounting offset that the calibration includes.
The held-out wrist-chain errors (medians of 5.85 and 6.24~mm, Table~\ref{tab:calib_results}) also exceed the 5~mm warning limit of Table~\ref{tab:calib_limits} while staying below its 15~mm failure limit. The fitted wrist cameras lie 7.7 and 3.9~mm and $3.1^\circ$ and $3.7^\circ$ (left and right) from the vendor's nominal mount, within the warning limits of Table~\ref{tab:calib_limits}.
Leave-one-board-out wrist errors are 5.15--7.51~mm (left) and 4.95--7.42~mm (right) in median.
Corner detections vary by 0.14--0.17~px between frames. Refitting the intrinsics and distortion changes the focal lengths by less than 0.3\% and does not reduce the wrist reprojection residuals of about 8~px. An independent implementation of the solver gives similar errors on the same captures.
Reaching the same pose along different paths moves a wrist camera by 3--3.5~mm (at most 6.6~mm), and adding joint scale, gravity droop, backlash, or link-geometry parameters to the model does not reduce the held-out error.
The colors and finish of the robot's visual materials are fitted to real images from six calibration captures and checked on four held-out ones, as overrides that leave the robot's physics unchanged.
The simulated gripper carries three patches, applied to the robot asset rather than to the vendor files: a convex decomposition of the palm into at most 64 hulls, because a single hull fills the concave palm and registers contact early; finger friction of 0.7 (static) and 0.55 (dynamic); and a 20~N drive on the driven finger joint, because its mimic partner otherwise halves the grip to about 5~N per finger.
The finger speed is limited to 0.17~m/s, with which a full closing takes 0.32~s in simulation against 0.35~s on the real gripper.
The arm joints keep the stiffness of their drives, and a damping per joint and arm is fitted to the real arms' responses to targets streamed at 100~Hz, in single-joint steps of $2.5$--$4^\circ$ around two postures at up to $9.3^\circ$/s, with the gripper but no held object.
On two validation sets per arm, the RMS tracking error falls from 0.48--0.61$^\circ$ with the previous damping to 0.06$^\circ$.
The fitted damping is an equivalent closed-loop quantity that also absorbs command processing and feedback dynamics; masses, inertias, torque limits, joint friction, and backlash are not identified, and other command modes, speeds, or payloads require new validation.

\FloatBarrier
\section{Data Engine Details}\label{app:datagen}

\paragraph{Simulation assets.}
For all 22 training objects, we used the existing assets and their physical parameters. The mass estimate in each asset may differ from the mass of the physical object. In the default training set, we multiply this estimate by a factor between 0.80 and 1.25 (Table~\ref{tab:dr}).
Friction coefficients are assigned by production batch without measuring individual materials. Nominal static friction coefficients range from 0.46 to 0.65 for the 22 training objects and from 0.40 to 0.60 for the 10 held-out objects in simulation.
We draw two independent multipliers uniformly from $[0.70,1.40]$, one for the object and one for the basket (Table~\ref{tab:dr}). Each multiplier scales both static and dynamic friction.
The layout-only variant (Sec.~\ref{sec:exp_expert}) retains each asset's original coefficients.
The friction coefficients of the gripper fingers are fixed at 0.7 (static) and 0.55 (dynamic).

\begin{table}[!hb]
\centering
\small
\caption{\textbf{Domain randomization of the default training data.} Physical parameters are sampled for every episode; appearance and sensor parameters only for the 70\% of the episodes rendered in the randomized visual mode; the other 30\% are clean. The tabletop and wall materials are CC0 PBR texture sets from \href{https://polyhaven.com}{Poly Haven}; none of them is used in the environment OOD evaluation of Appendix~\ref{app:exp_details}.}
\label{tab:dr}
\begin{tabularx}{\linewidth}{p{0.18\linewidth}p{0.25\linewidth}X}
\toprule
Group & Factor & Range or distribution \\
\midrule
\multirow{4}{*}{Layout} & Object position, yaw & station frame $x\in[-0.45,0.45]$~m, $y\in[0.28,0.62]$~m; yaw $\in[-180^\circ,180^\circ]$ \\
\addlinespace[3pt]
 & Object rest face & five cartons: one of four stable faces; chocolate bar: one of two; others: default face \\
\addlinespace[3pt]
 & Basket position, yaw & station frame $x\in[-0.28,0.28]$~m, $y\in[0.34,0.56]$~m; yaw $\in[-90^\circ,90^\circ]$ \\
\addlinespace[3pt]
 & Constraints & object--basket gap $\ge20$~mm; object 0.24--0.65~m and basket 0.28--0.585~m from the same arm base; table-edge margin $\ge22$~mm ($\ge20$~mm for the basket); head-camera visibility $\ge77\%$ \\
\midrule
\multirow{2}{*}{Object physics} & Mass; center of mass & $\times[0.80,1.25]$; offset within $\pm3$~mm \\
\addlinespace[2pt]
 & Friction; restitution & static and dynamic asset values $\times$ a common factor in $[0.70,1.40]$; $[0,0.15]$ \\
\midrule
Basket physics & Mass; friction; restitution & $\times[0.80,1.25]$; static 0.5 and dynamic 0.4 $\times$ a common factor in $[0.70,1.40]$; $[0,0.12]$ \\
\midrule
\multirow{5}{*}{Appearance} & Tabletop material & one of 161 PBR materials, uniform; texture coordinates $\times[0.75,2.5]$, rotation in $[0^\circ,360^\circ)$, random offset; each color channel $\times[0.80,1.15]$ in 35\% of randomized episodes \\
\addlinespace[3pt]
 & Wall material & one of 116 PBR materials on the backdrop and on the side partition, the same on both in half of the randomized episodes; one repeat per meter, scaled by $[0.75,1.45]$, random offset \\
\addlinespace[3pt]
 & Basket & original in 35\% of randomized episodes; otherwise a solid color (70\%: one of 16, each channel $\times[0.86,1.14]$, with a metallic, glossy, or matte-to-satin finish) or one of 141 tabletop materials, excluding concrete and plaster (30\%) \\
\addlinespace[3pt]
 & Lighting & in 80\% of randomized episodes, one of five presets with weights 10:28:14:13:15, the last with random RGB colors for the key and side lights; gain $\times[0.94,1.06]$; color temperature $\pm100$~K \\
\addlinespace[3pt]
 & Strong lighting & in the other 20\%, one side $3$--$4.5\times$ brighter and the other dimmed to $0.25$--$0.45\times$ \\
\midrule
\multirow{2}{*}{Sensor} & Exposure; gain; noise & $\pm0.30$~EV; per-channel gain $1\pm0.035$; Gaussian noise $\sigma=1.25$ gray levels \\
\addlinespace[2pt]
 & Camera intrinsics, extrinsics & not randomized \\
\bottomrule
\end{tabularx}
\end{table}

\paragraph{Asset library checks.}
All assets in the library passed the following physical checks before release.
We query the live PhysX body with 69,120 rays per asset, a denser grid than the 13,824 rays used for the experimental assets (95th percentile at most 2~mm, maximum at most 5~mm, and at most 2\% one-sided hits in every grid phase), and then run drop and grasp tests in a 480~Hz MuJoCo fixture. Each simulated object is dropped from 30~mm at $0^\circ$, $7^\circ$, and $15^\circ$ and must rest within 1~mm of drift over the final second, and jaws close at 8 and 14~N on every required grip site, requiring a lift of more than 50~mm with less than $10^\circ$ of tilt and both jaws loaded.

\paragraph{World checks.}
The structural audit of a world rejects joint relations that reference missing bodies and requires exactly one articulation root per arm.
The live probe requires each arm to track unloaded joint targets within 0.035~rad, bilateral finger contact of at least 1~N, gripper openings within 3~mm of the command, and every camera within 4~mm and $1^\circ$ of its calibrated mount; one complete pick-and-place is then executed, and the exported episode is read back frame by frame.
In the photo-reconstructed workcell workflow, a 4~s settling check further bounds each object's drift (0.5~mm), penetration (2~mm), and tilt ($1^\circ$).
In an end-to-end test of the phone workflow, the structural audit rejected an exported world with stale joint references before any data were generated.

\paragraph{Success criterion for simulated demonstration collection.}
At the end of the settling period, the collection label for each episode is
\begin{equation}
\begin{aligned}
s=\ &\mathbf{1}\!\left[\mathbf{c}\in\mathcal{V}_{\mathrm{in}}\right]\cdot
\mathbf{1}\!\left[z_{\mathrm{floor}}-3\,\mathrm{mm}\le z_{\min}\le z_{\mathrm{rim}}+20\,\mathrm{mm}\right]\\
&\cdot\mathbf{1}\!\left[d_{\mathrm{wall}}\le 2\,\mathrm{mm}\right]\cdot
\mathbf{1}\!\left[\|\mathbf{v}\|\le 0.05\,\mathrm{m/s}\right]\cdot
\mathbf{1}\!\left[f_{\mathrm{finger}}\le 0.5\,\mathrm{N}\right],
\end{aligned}
\label{eq:success}
\end{equation}
where $\mathbf{c}$ is the object's center of mass, $\mathcal{V}_{\mathrm{in}}$ the inner volume of the basket (95~mm rim), $z_{\min}$ the object's lowest point, $d_{\mathrm{wall}}$ the largest protrusion of its footprint beyond the inner walls, $\mathbf{v}$ its velocity, and $f_{\mathrm{finger}}$ the maximum magnitude of the net contact force over all four fingers.
For tall round objects standing upright (height at least 115~mm, top-view aspect ratio at least 0.85) whose lowest point lies within 20~mm of the basket floor, the first condition constrains only the horizontal position of $\mathbf{c}$ and requires it to be above the floor.

\begin{figure}[htbp]
    \centering
    \begin{subfigure}[b]{0.327\linewidth}\includegraphics[width=\linewidth]{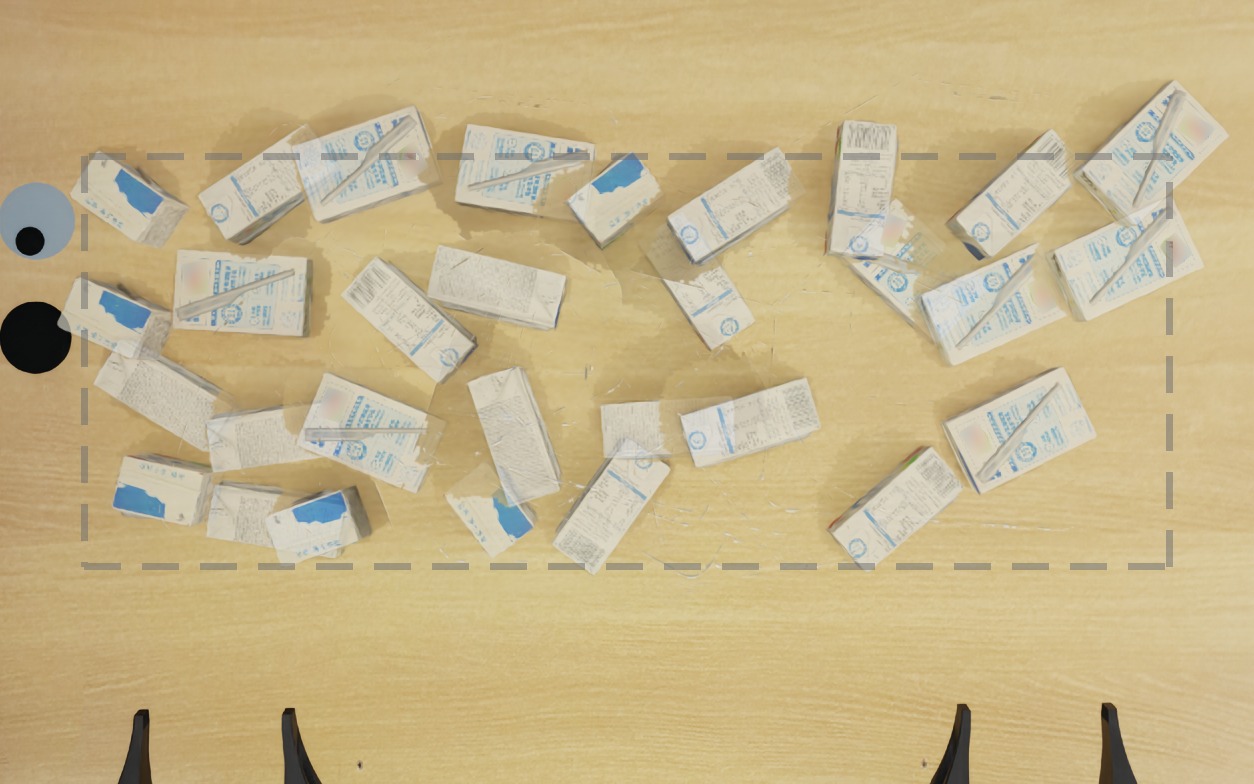}\caption{Milk carton}\end{subfigure}\hfill
    \begin{subfigure}[b]{0.327\linewidth}\includegraphics[width=\linewidth]{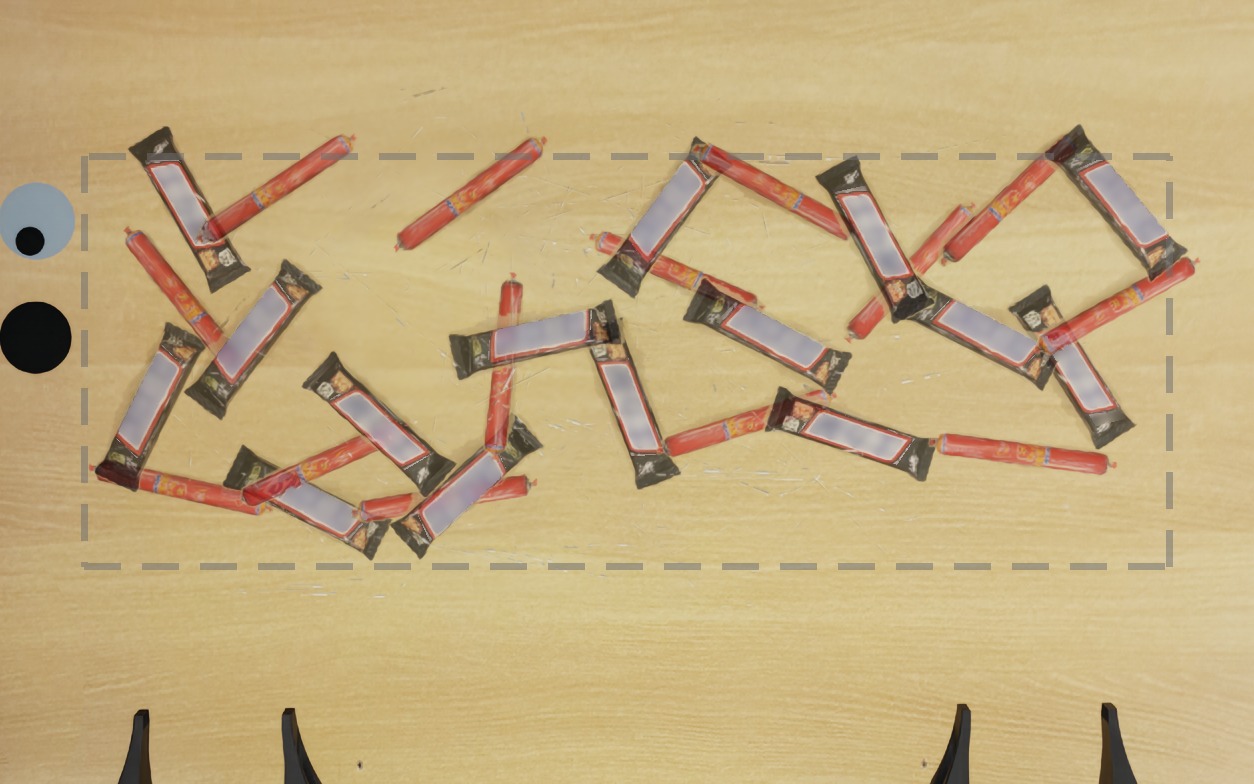}\caption{Sausage and chocolate bar}\end{subfigure}\hfill
    \begin{subfigure}[b]{0.327\linewidth}\includegraphics[width=\linewidth]{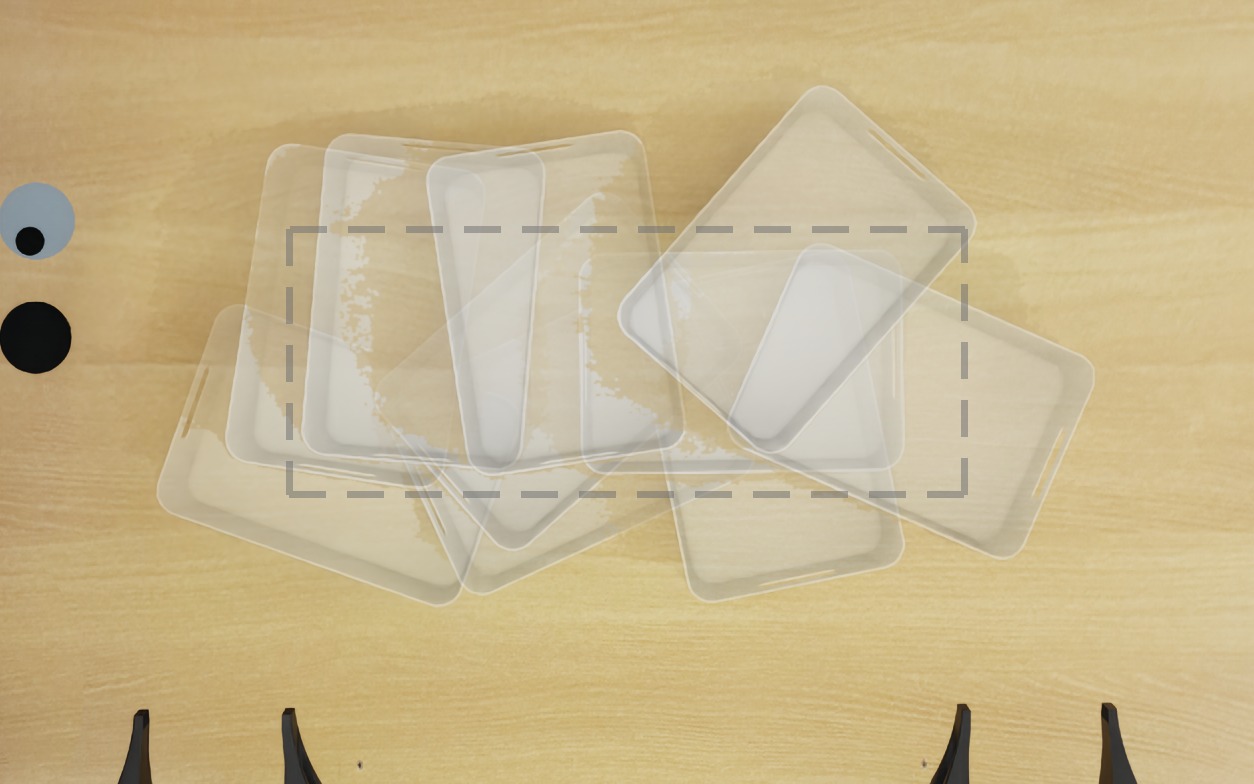}\caption{Basket}\end{subfigure}
    \caption{\textbf{Initial-state distribution.} Top-down views in the station frame, with the gripper fingertips at the bottom. Sampled initial poses of (a) a milk carton, (b) a sausage and a chocolate bar, and (c) the basket are overlaid on the empty table; dashed boxes mark the sampling regions of the footprint centers. The two disks on the left are cable grommets.}
    \label{fig:layout}
\end{figure}

\paragraph{Layout.}
Layouts are written in a station frame whose origin is the midpoint between the two arm bases, with $x$ pointing from the left base to the right base along the front edge of the table and $y$ pointing into the table.
The object's footprint center is drawn from $x\in[-0.45,0.45]$~m, $y\in[0.28,0.62]$~m with yaw in $[-180^\circ,180^\circ]$; the basket's center from $x\in[-0.28,0.28]$~m, $y\in[0.34,0.56]$~m with yaw in $[-90^\circ,90^\circ]$.
Five objects (the toothpaste carton, both milk cartons, the cookie carton, and the soap carton) have four registered stable faces each. The chocolate bar has two. We sample one face per episode. All other objects keep their default face.
Up to 512 candidates are drawn per layout until one passes the checks listed in Table~\ref{tab:dr}.
These checks do not verify feasibility, which the expert decides before moving, so the regions can be set wide; Fig.~\ref{fig:layout} overlays sampled poses on the empty table.
A layout for which neither arm has a complete plan is replaced, at most 20 times per episode, and an episode allows up to three execution attempts (at most two retries with a new layout before being abandoned).

\paragraph{Expert.}
Grasp candidates enumerate the object's graspable horizontal axes, grasp offsets along its long axis, and approach tilts from $0^\circ$ to $58^\circ$ in three passes that progressively relax the constraints; two $180^\circ$ wrist orientations are considered only for vertical approaches ($0^\circ$), whereas tilted grasps keep only the orientation with the wrist camera above the gripper. The tool height of each grasp keeps the fingertips above the table while the palm and the wrist camera clear the top of the object.
Tall round objects standing upright, as defined for Eq.~\eqref{eq:success}, are instead grasped on the body near 0.42 of their height (within 0.28--0.55), with a steep side approach of $58^\circ$--$82^\circ$.
Every candidate is checked for collisions of the whole arm, the palm, the wrist camera, and the grasped object against the table, the side partition, the back curtain, the hollow basket (walls and cavity treated separately), and the idle arm, both at waypoints and along the transitions between them, and the placement is chosen among several positions and yaws inside the basket.
Execution follows smooth, continuous trajectories: paired motions blend segments with quadratic B\'ezier corners and a 1-D constant-acceleration velocity envelope (TOPP) sampled via PCHIP, while single-segment vertical lifts use raised-cosine S-curve profiles; the gripper opens during free motion and closes until both fingers are in stable contact.

\FloatBarrier
\section{Policy and Deployment Details}\label{app:safety}

\subsection{Learned Policy Details}\label{app:policies}

\paragraph{\pizero (StarVLA) training, packaging, and serving.}
\pizero~\citep{black2025pi05} is fine-tuned with StarVLA~\citep{starvla2026} at a pinned upstream revision, extended with versioned patches rather than a fork, in an isolated Python~3.10 GPU environment.
The built-in dual-arm PiPER data configuration reads 20~Hz LeRobot v2.1 episodes with an action horizon of $H=30$ steps (1.5~s).
Each inference call takes three RGB views in fixed order (head, left wrist, right wrist; captured at $640\times480$, resized and padded to $224\times224$), the 14-dimensional joint state, and a language instruction, and returns unnormalized absolute joint targets using saved 1st--99th percentile (q99) normalization statistics; its training configuration is given in Appendix~\ref{app:exp_details}.
Because the upstream loader writes index and statistics caches alongside metadata (including pickle step indices), training reads from a local dataset view linking only metadata, parquet, and video files; any pickle files present in the source dataset are never linked and trigger a warning, while reusing an existing view clears StarVLA's stale caches and rejects any foreign pickle files in the view, leaving the source dataset untouched.
The exporter packages the policy card, model configuration, normalization statistics, and safetensors weights together and rejects pickle files. The optional \code{-{}-hash} flag adds the SHA-256 digest of the weights to the card. At startup, the server verifies the weights if the digest is present and logs a warning otherwise.
Both export and server startup also verify that the model's action horizon equals the 30-step chunk length declared in the card, because upstream frameworks can otherwise train or infer silently on zero-padded steps.
Weights fine-tuned with this code inherit the license terms of public \pizero.

\paragraph{Lossless inference optimization.}
The StarVLA server defaults to eager BF16 inference and provides an optional lossless CUDA Graph mode (\code{-{}-cuda-graph}, enabled by a separate versioned patch and requiring BF16).
We admit only optimizations whose outputs match the eager path bit for bit in the checks below, so that inference acceleration cannot silently perturb closed-loop trajectories or confound sim-to-real evaluation, as 10 iterative denoising steps amplify small BF16 rounding differences.
On an RTX~4090 (24~GB, PyTorch~2.6, BF16, 10 denoising steps, 30-step chunk, three $640\times480$ RGB views), this mode cuts steady-state WebSocket latency from 115.3~ms to 79.0~ms (range 76.8--80.8~ms; 31.5\%, $1.46\times$) and first-request latency from $\approx 450$~ms in eager mode ($\approx 870$~ms under on-demand graph capture) to 89.4~ms (Table~\ref{tab:pi05_opt}).
Memory use rises modestly from 7,646~MiB to 8,066~MiB VRAM, and an independent repeat run measured 78.3~ms steady-state and 81.1~ms on the first request.
Six changes produce this speedup without altering BF16 accumulation order:
\begin{enumerate}[leftmargin=*, itemsep=2pt, label=(\roman*)]
\item \textbf{Unrolled denoising loop.} Unrolling the 10-step flow-matching loop removes per-step GPU-to-CPU scalar synchronization, while masks, position IDs, and RoPE are precomputed outside the loop.
\item \textbf{Static-buffer CUDA Graphs.} SigLIP~\citep{zhai2023sigmoid}, the VLM prefix, and all 10 denoising steps are captured into static-buffer graphs with explicit noise inputs, falling back to eager mode for multi-sample batches or non-default step counts.
\item \textbf{Three-stream batch-1 vision encoding.} The three camera views run through SigLIP at batch size~1 on separate CUDA streams (cutting vision time from 76.34~ms to 71.73~ms), avoiding the 0.0145 normalized max drift introduced by batching all three views into a single batch-3 BF16 pass.
\item \textbf{Threaded CPU preprocessing.} RGB conversion, resizing and padding, and tensor packing run across CPU threads (3.79~ms to 1.82~ms).
\item \textbf{Concurrent expert projections.} Q/K/V and gate/up GEMMs in the action expert launch on separate CUDA streams without changing GEMM shapes.
\item \textbf{Startup pre-capture.} Capturing the graphs with synthetic images and zero noise before opening the WebSocket listener removes the cold-capture spike on the first request.
\end{enumerate}
Across six fixed-input, fixed-noise checks---covering single-sample graph execution, two-sample eager fallback, custom step counts, and repeated-request consistency---unnormalized float32 actions match the eager baseline bit for bit (0.0 max absolute difference).
By contrast, optimizations that alter BF16 accumulation or reduction order are excluded: custom fused GeGLU and adaRMSNorm kernels reach 71.8~ms mean latency at 10,508~MiB VRAM, but 10 denoising steps amplify per-step rounding differences to up to 0.00917~rad ($\approx 0.53^\circ$) at the joints and 0.39~mm at the gripper under fixed noise.

\begin{table}[htbp]
\centering
\small
\caption{\textbf{Ablation of the StarVLA \pizero lossless inference stack on an RTX~4090} (BF16, 10 denoising steps, 30-step chunk, three $640\times480$ RGB views, 14-D state). The server defaults to eager BF16 inference; the optional \code{-{}-cuda-graph} mode matches eager outputs bit for bit under fixed input and noise.}
\label{tab:pi05_opt}
\begin{tabularx}{\linewidth}{>{\raggedright\arraybackslash}p{0.28\linewidth}ccc>{\raggedright\arraybackslash}X}
\toprule
Server configuration & Steady (ms) & 1st req. (ms) & VRAM (MiB) & Numerical fidelity (fixed noise) \\
\midrule
StarVLA eager baseline & 115.3 & $\approx 450$ & 7,646 & Reference eager path \\
\addlinespace[3pt]
+ Unrolled loop \& CUDA Graph & 85.5 & $\approx 870$ & -- & Bit-identical (0.0 max diff); cold capture on 1st call \\
\addlinespace[3pt]
+ 3-stream SigLIP \& CPU threads & 80.0 & $\approx 900$ & 7,948 & Bit-identical (0.0 max diff) \\
\addlinespace[3pt]
+ Expert streams \& pre-capture (opt-in) & 79.0 & 89.4 & 8,066 & Bit-identical across 6 checks (0.0 max diff) \\
\midrule
Custom fused GeGLU/adaRMSNorm (lossy) & 71.8 & 74.4 & 10,508 & Up to 0.00917~rad ($0.53^\circ$) / 0.39~mm; excluded \\
\bottomrule
\end{tabularx}
\end{table}

\paragraph{INTACT.}
A shared ResNet-18~\citep{he2016resnet} with per-camera batch normalization encodes each view into eight tokens by attention pooling. Two cross-view attention layers and a projection yield the 192-dimensional state $z_t$.
The predictor estimates $\hat z_{t+32}=z_t+\Delta z_t$ and the future command embedding. Training uses both the encoded and predicted future states as goals. At deployment, the predicted state supplies the goal. The last command gates a projection of $\Delta z_t$. The four-layer Transformer decoder predicts ten coefficients per action dimension for a fixed Gaussian basis spanning 32 steps.

As in training, the client resizes each $640\times480$ view to $320\times240$, applies JPEG compression at quality 95, and resizes the decoded image to $224\times224$. Joint commands and targets are normalized with training statistics. The client checks the model ID and control period at the WebSocket handshake and runs in \code{serial} mode on a fixed clock.

\subsection{Code as Policies: Workflow, Fidelity, and Reference Studies}\label{app:codepolicy}

\paragraph{Contract-bound evaluation.}
The code-policy harness (\code{r2s2r code-policy}) separates the evaluation engine from the task directory, which holds the task contract, robot URDF/MJCF, meshes, camera calibration, and MuJoCo task backend.
The harness compares the SHA-256 hashes of the task contract and backend with their recorded values to detect changes to the task or its acceptance thresholds. The asset audit checks solid STL meshes for outward normals and positive signed volume to catch inverted faces from double-sided USD exports.
Static analysis of the controller's abstract syntax tree flags backend imports and potential access to privileged state, such as ground-truth poses or simulator handles. A hash-linked log records evaluation and gate results alongside the corresponding policy hashes for later review.
Coding agents iterate on deterministic development regimes with Common Random Numbers and can freeze a controller only after the exact candidate hash clears every safety and success threshold on a disjoint sealed split.

\paragraph{Simulation fidelity and hardware calibration.}
Reusable MuJoCo fidelity helpers model hardware effects that commonly break sim-to-real transfer: finite gripper speeds (40--60~mm/s), physical jaw stops below the commanded limit, unloaded and loaded PD gravity droop, oblique stereo depth bleed along front and back container walls, and coupled scaling of geom and contact-pair friction (needed because explicit contact pairs in MuJoCo otherwise override geom friction).
Companion evaluation utilities provide post-settle container grading and lazy on-demand camera rendering so multi-hundred-episode sweeps run efficiently on CPU.
Once a candidate passes the core development regimes (Stage~1) with 100\% safety, a speed-capped trial export (75\% velocity scaling by default) preserves the bound contract and AST/safety checks so an operator can perform early supervised hardware runs.
Measured round-trip latency, physical jaw limits, jaw-release timing, gravity droop, and stereo wall bleed are then folded into the MuJoCo backend---with an explicit contract rebind whenever robot or sensor parameters change---before Stage-2 stress-regime tuning and final sealed gating.
This manual calibration during controller development is separate from the automated failure-replay and recovery-data loop planned for learned policies in Sec.~\ref{sec:futurework}.
The same agent-driven iterative workflow---having coding agents refine a Python controller against automated simulation diagnostics and acceptance checks---is also used to develop the privileged-state data-collection expert in Sec.~\ref{sec:datagen}, though that expert runs in Isaac Sim rather than MuJoCo.

\paragraph{Agent portability and experience cards.}
Every harness command runs locally with Python, NumPy, SciPy, and MuJoCo, requires no model API keys, and outputs structured text and JSON diagnostics.
Both multimodal and text-only coding agents can work from any CLI, composing reusable classical primitives for RGB-D perception, kinematics, collision-aware grasping and placement, and droop-tolerant execution against the same deterministic gate.
Beyond the PiPER ROS~2 bridge, a generic four-callback 100~Hz HTTP transport lets frozen controllers target other robot arms without vendor-specific glue.
Diagnosed simulation and real-robot failure modes are written up in a searchable Experience Card library and paired with new development stress regimes so solved issues do not regress.
The library currently holds 14 cards spanning four domains: asset and sensing artifacts (inverted STL normals, flat or glossy objects, and stereo depth bleed along object tops and container walls), grasp and placement geometry (collision-free oriented-box grasping, behind-container reaching, and crowded-bin 2D slot placement), bimanual coordination (zero-wait arm overlap, empty-table container locking, and retiring-arm occlusion), and closed-loop hardware execution (mid-transit disturbance recovery, 100~Hz smooth streaming, PD gravity droop, and physical gripper encoder gating).

\paragraph{Desktop quickstart and dual-arm PiPER reference study.}
For quick onboarding without private assets or hardware, the repository provides a procedural 6-DOF spherical-wrist example with a parallel-jaw gripper and a simulated hardware bridge (\code{code\_policy\_6dof}).
From a fresh checkout on CPU MuJoCo, users can validate the contract, evaluate on development regimes, run the sealed gate, freeze a bundle, and execute a read-only \code{-{}-check-only} pre-flight against the simulated bridge.

For the Code as Policies results in Table~\ref{tab:main}, we ran supervised trials on the robot using the same controller version as the repository's 22-object PiPER example (\code{code\_policy\_piper\_retail}). This version supports speed-capped trials (\code{export-trial}) but has not met the 100\% safety threshold required in simulation for a frozen release. The example uses object meshes from our simulation asset library, downloaded separately and verified by SHA-256.

In a separate study, we tested disturbance recovery and bimanual coordination on an eight-object dual-arm PiPER RGB-D pick-and-place task (\code{piper\_pickbin}, Table~\ref{tab:pickbin_gauntlet}). This study is independent of the 22-object evaluation. Its assets are excluded from the public repository because of restrictions on the use of commercial packaging.
Across its deterministic 8-regime $\times$ 50-episode (400-episode) MuJoCo stress suite, the controller completes 378/400 episodes and places 822/849 object instances while keeping the bin upright in 400/400 episodes.
Because these regimes were used during development, the numbers measure closed-loop recovery and safety under stress rather than held-out generalization. On the reference PiPER workcell, the frozen controller for the eight-object study was verified over the ROS~2 HTTP bridge with color-aligned RealSense depth and explicit command-enable opt-in. Commissioning progressed from read-only pre-flight checks without motion through speed-capped, step-bounded trial runs to full bimanual execution with immediate homing recovery.

\begin{table}[htbp]
\centering
\small
\caption{\textbf{Simulation stress-suite results for the 8-object dual-arm PiPER \code{piper\_pickbin} code-policy reference study} (MuJoCo CPU, fixed seed 20261127). Each item is one object instance in one episode. Results measure closed-loop recovery and safety on development stress regimes. The separate 22-object evaluation in simulation and the real world is reported in Sec.~\ref{sec:exp_main}.}
\label{tab:pickbin_gauntlet}
\begin{tabular}{llcc}
\toprule
Regime & Perturbation / scenario & Episodes passed & Items in bin \\
\midrule
R1 & Bin moved before release & 48 / 50 & 96 / 100 \\
R2 & Item moved during approach & 45 / 50 & 94 / 100 \\
R3 & Mid-air drop recovery & 47 / 50 & 72 / 75 \\
R4 & Items close to the bin edge & 46 / 50 & 96 / 100 \\
R5 & Close items, clutter & 50 / 50 & 125 / 125 \\
R6 & Bimanual overlap and relay & 49 / 50 & 99 / 100 \\
R7 & Flat, soft, and glare-trap items & 46 / 50 & 94 / 100 \\
R8 & Lying long items, crowded bin & 47 / 50 & 146 / 149 \\
\midrule
Total & All 8 regimes (400/400 bins upright) & 378 / 400 & 822 / 849 \\
\bottomrule
\end{tabular}
\end{table}

\subsection{Station Console Architecture and Execution Strategies}\label{app:console}

\paragraph{Three-tier station runtime and recording.}
The station console is a deployment and recording tool adapted from EVA-Client (Apache-2.0) and organized into five ordered internal layers with one-way dependencies from core types and robot adapters up to runtime orchestration, browser UI, and station entry points (\code{r2s2r deploy check}, \code{r2s2r deploy run}).
\begin{enumerate}[leftmargin=*, itemsep=2pt, label=(\roman*)]
\item \textbf{GPU policy servers} run in isolated Python~3.10 (StarVLA) or Python~3.12 (INTACT) environments and communicate with the station only over msgpack WebSocket (never pickle) via registered StarVLA, INTACT, OpenPI, and Real-Time Chunking clients.
\item \textbf{The PyTorch-free station runtime} runs in Python~3.12 with ROS~2 Jazzy, natively or in an optional container. It supports switchable transports (ROS~2, optional ZeroMQ, and offline dataset playback) alongside joint-space and end-effector-pose control backed by chained Levenberg--Marquardt IK (PyRoki~\citep{kim2025pyroki}). Operators interact through a browser console for device setup, teleoperation recording, live policy debugging, and evaluation, or through a headless CLI and an out-of-band ZeroMQ control channel that share one command queue off the per-step control path.
\item \textbf{The ROS~2 hardware adapter} resides in the shared hardware layer, owns the four SocketCAN buses exclusively, enforces the motion-safety checks of Sec.~\ref{sec:deploy}, and exposes a 30~Hz JSON status topic together with standard ROS~2 services.
\end{enumerate}
Leader-arm teleoperation and policy execution share one station process with single-owner mutual exclusion: switching to teleoperation revokes policy command authorization so leader following and policy control cannot drive the arms simultaneously, and returning to policy control requires explicitly re-enabling authorization.
Both modes write aligned LeRobot v2.1 episodes with per-episode quality flags, and teleoperation additionally stores timestamp-alignment records and depth streams.
Before opening any hardware device, \code{r2s2r deploy check} validates the environment and station configuration: it rejects placeholder CAN-adapter or camera serials, verifies that no loaded compiled extension links against the NumPy~1.x C API (preventing crashes under NumPy~2, since ROS~2 Jazzy is built against Ubuntu~24.04's NumPy~1.26 while its Python message support avoids the NumPy C API), checks available disk space ($\ge 50$~GB), and enforces single-rate dataset integrity.

\paragraph{Policy and deployment CI checks.}
Alongside repository-wide lint and hygiene checks, Linux CI enforces three policy- and deployment-specific gates:
(i)~static one-way import-layer rules separating station, policy, and stage packages;
(ii)~a Python~3.10 check exercising the native StarVLA CLI entry points without an injected source path; and
(iii)~a clean Python~3.12 virtual-environment install of the station extras confirming that PyTorch is not installed and that station and hardware modules import without loading PyTorch, policy, training, serving, or code-policy packages.
The Python~3.12 pytest suites (including headless CPU MuJoCo RGB-D rendering via OSMesa) are run locally before each pull request rather than on CI.

\paragraph{Transfer-critical execution details.}
Four deployment details are critical for zero-shot transfer of the learned policies (Sec.~\ref{sec:intro}) and are made explicit in our artifacts and pre-start checks:
\begin{itemize}[leftmargin=*, itemsep=2pt]
\item \textbf{One time base (control period).} The control period is recorded in the dataset, the policy card, and both the StarVLA (\code{control\_hz}) and INTACT (\code{period\_s}) handshake frames. Both clients verify handshake rate consistency against their station model configs on connect, while the station configuration must still set the publish rate to match; unified cross-backend enforcement across all servers (including OpenPI) and \code{publish\_rate} is not yet implemented.
\item \textbf{Initial gripper opening.} A starting jaw width on hardware that differs from the simulated start (100~mm) places the first observation of every real episode outside the training distribution. Both real-robot teleoperation and policy deployment therefore default to a 100~mm maximum opening in the hardware adapter, and the pre-start check propagates that single setting to the console's setup pose and open-gripper target so homing, setup, and episode start cannot diverge.
\item \textbf{Action-chunk execution.} Asynchronous execution with linear overlap blending (\code{async}) eliminated the chunk-boundary oscillation seen under synchronous execution (\code{sync}) while carrying objects.
\item \textbf{Pre-start velocity-headroom check.} Before motion, the pre-start check sends a synthetic observation at the setup pose to the policy server, measures round-trip latency, and warns if the returned chunk requires joint velocities above the driver's configured policy speed limit, which would otherwise cause tracking lag and trigger a $10^\circ$ tracking-error stop.
\end{itemize}

\paragraph{Chunk-execution strategies.}
Table~\ref{tab:strategies} lists the chunk schedulers. In the 20~Hz control configurations, \pizero supports \code{async} and \code{sync}, and INTACT uses only \code{serial}.
In \code{async} mode, inference time counts toward the background loop period. The loop waits only for the remainder of the period.
If $k$ actions have been consumed since the previous update, the buffer trims the first $\min(k,k_{\max})$ actions from the incoming chunk, where $k_{\max}$ is set by \code{latency\_k} (zero by default).
If fewer than $m_{\min}=8$ actions remain, the buffer repeats the last action to reach 8 steps. It then blends the two chunks linearly over their overlap and appends the rest of the new chunk.

\begin{table}[htbp]
\centering
\small
\caption{\textbf{Chunk-execution strategies in the station console.} Depending on the policy and strategy, operators can adjust the execution horizon, inference rate, publish rate, and latency trim (\code{latency\_k}).}
\label{tab:strategies}
\begin{tabularx}{\linewidth}{>{\raggedright\arraybackslash}p{0.15\linewidth}>{\raggedright\arraybackslash}p{0.28\linewidth}>{\raggedright\arraybackslash}X}
\toprule
Strategy & Schedule / blending & Intended use in \method \\
\midrule
\code{async} & Background loop ($f_{\mathrm{inf}}$, default 3~Hz); linear crossfade over overlap ($m_{\min}=8$) & Default for \pizero (StarVLA); smooth continuous motion verified on hardware \\
\addlinespace[4pt]
\code{sync} / \code{serial} & Blocking chunk execution; optional fixed-clock mode & Required \code{serial} mode for stateful policies such as INTACT; diagnostic baseline for \pizero \\
\addlinespace[4pt]
\code{naive} & Background loop; front-trim by \code{latency\_k} and whole-chunk replacement & Low-overhead latency-compensated baseline without blending \\
\addlinespace[4pt]
\code{act} & Background loop; exponential temporal ensembling ($\exp(-m \cdot i)$)~\citep{zhao2023learning} & Smoothing noisy predictions across overlapping chunks \\
\addlinespace[4pt]
\code{rtc} & Background loop with \code{prev\_action} server guidance~\citep{black2025real} & High-rate Real-Time Chunking servers (\code{openpi\_rtc}) \\
\bottomrule
\end{tabularx}
\end{table}

\paragraph{Staged policy release.}
Across both learned and code policies, new deployments follow an operator-supervised three-stage release (software enforcement is on the roadmap; Sec.~\ref{sec:limitation}):
\begin{enumerate}[leftmargin=*, itemsep=2pt]
\item \textbf{Shadow validation.} Simulation preview or single-chunk preview before committing motion in the station console for learned policies, or read-only pre-flight checks without motion for code policies.
\item \textbf{Reduced-speed supervised execution.} Hardware runs capped at the default 0.3~rad/s policy speed limit in the ROS~2 driver, or speed-capped and step-bounded trial runs for code policies.
\item \textbf{Normal operation.} Raising the driver speed cap up to 1.5~rad/s, or running frozen code controllers at nominal speed.
\end{enumerate}

\section{Experimental and Implementation Details}\label{app:exp_details}

This section details the setup of the experiments in Sec.~\ref{sec:exp}: the evaluation protocol, the objects, the datasets, and the training configurations.

\paragraph{Evaluation protocol.}
Table~\ref{tab:eval_settings} compares ID and environment OOD. In both settings, the Isaac Sim evaluator for \pizero and INTACT retains only layouts solved by the expert under the corresponding conditions.
In ID and object OOD, half the episodes use clean renderings and half use randomized renderings, compared with 30\% and 70\% in training. Randomized episodes in these two settings draw materials and lighting from the training ranges (Table~\ref{tab:dr}).
In environment OOD, every episode uses one of eight held-out tabletop textures, one of six pairs of wall images, and one of six held-out basket textures. The key light and each side light receive independently sampled RGB colors.
For object OOD, we use the first sampled layout regardless of expert success. The reference plan assigns each of the ten held-out objects five clean and five randomized episodes per seed (2026, 2027, and 2028).
The Isaac Sim evaluator for learned policies relaxes three requirements of the collection criterion in Eq.~\eqref{eq:success}. It imposes no speed threshold, checks wall clearance only at and below the rim, and allows the center of mass of any object on the basket floor to lie above the rim.
On the robot, we test the physical counterpart of each of the 22 training objects in one normal and one hard placement per side (88 ID trials). Hard placements lie at the boundary of the arms' reachable region. Objects remain within the data-generation regions. Basket orientation is arbitrary, with the center constrained to the sampling window. Under rotating disco-ball illumination, we test one normal and one hard placement per object (44 environment OOD trials), with room lights on in half the trials and off in the rest. We test each of 20 held-out objects once per side (40 object OOD trials).
For each policy in Table~\ref{tab:cost}, we run 10 ID trials per training object (5 per side, 60 total) on the robot. Environment OOD uses 7 trials per object (3 left and 4 right) plus 2 additional trials on one hard-to-grasp object (44 total). The object OOD protocol is unchanged.
All three variants in Table~\ref{tab:expert} use the same 22 objects for ID and environment OOD evaluation in both domains. Each has 88 ID, 44 environment OOD, and 40 object OOD trials on the robot.

\begin{table}[ht]
\centering
\small
\caption{\textbf{ID and environment OOD settings in simulation and on the robot.} The simulation columns describe \pizero and INTACT in Isaac Sim. Bold entries mark changes from ID. Object OOD uses the ID rendering conditions with held-out objects (Table~\ref{tab:objects}).}
\label{tab:eval_settings}
\setlength{\tabcolsep}{3pt}
\begin{tabularx}{\linewidth}{l*{5}{>{\centering\arraybackslash}X}}
\toprule
 & \multicolumn{3}{c}{Simulation} & \multicolumn{2}{c}{Real world} \\
\cmidrule(lr){2-4}\cmidrule(lr){5-6}
 & ID (clean) & ID (rand.) & OOD (Env.) & ID & OOD (Env.) \\
\midrule
Physics  & Randomized & Randomized & Randomized & Real & Real \\
\midrule
Tabletop & Calibrated & 161 materials & \textbf{8 unseen textures} & Workcell & Workcell \\
Walls    & Calibrated & 116 materials & \textbf{6 image pairs} & Workcell & Workcell \\
Basket   & Calibrated & Varied in 65\% & \textbf{6 unseen textures} & Workcell & Workcell \\
Lighting & Calibrated & Colored in 15\% & \textbf{Colored in all} & Room & \textbf{Disco ball} \\
Imaging  & None & Perturbed & Perturbed & Real camera & Real camera \\
\bottomrule
\end{tabularx}
\end{table}

\paragraph{Objects.}
Table~\ref{tab:objects} counts distinct objects within each set, irrespective of placement or trial count.
We used existing assets for the 22 training objects without taking new photographs or weighing the corresponding products. Some drink bottles were partially filled during real-robot trials.
Object OOD covers 10 objects in simulation (4 drinks, 3 packaged foods, and 3 household items) and 20 on the robot (packaged foods and drinks, fruit, and household and office items).
The 1,200 simulated and 180 teleoperated demonstrations cover the same six objects.

\begin{table}[ht]
\centering
\footnotesize
\renewcommand{\arraystretch}{0.92}
\caption{\textbf{Training and held-out objects.} $^{\ast}$ marks the 6 training objects in the comparison with teleoperation.}
\label{tab:objects}
\setlength{\tabcolsep}{3pt}
\begin{tabular*}{\linewidth}{@{\extracolsep{\fill}}lll}
\toprule
Training objects (22) & Object OOD, simulation (10) & Object OOD, real world (20) \\
\midrule
Colgate toothpaste carton & Master Kong green tea & Sugar-free cola \\
Asahi Dry Zero can & Oriental Leaf black tea & Banana \\
Wanglaoji herbal tea$^{\ast}$ & Annie's mac and cheese & Tissue pack \\
Master Kong jasmine tea & Dawn Ultra dish soap & Tape measure \\
Uni-President milk tea & Elevate ice cream scoop & Marker pen \\
Nongfu Spring water$^{\ast}$ & Slim soap dispenser & Oriental Leaf black tea \\
Coca-Cola bottle$^{\ast}$ & Smoked paprika (75~g) & Master Kong green tea \\
Nescaf\'e latte$^{\ast}$ & Coconut Palm drink carton & Evergrande mineral water \\
Sprite & Milk drink (300~mL bottle) & Mizone drink \\
Minute Maid orange & Yoplait strawberry yogurt multipack & Apple \\
Suntory oolong tea &  & Mango \\
Oriental Leaf jasmine tea &  & Pear \\
Coca-Cola slim can &  & Fig \\
Extra lemon gum bottle &  & Puzzle cube \\
Extra mint gum bottle &  & Adhesive tape \\
Yili milk carton$^{\ast}$ &  & Packaged bread \\
Yili Satine milk carton &  & Sachima pastry \\
Oreo cookie carton$^{\ast}$ &  & Oreo cookies \\
Snickers bar &  & Hex screwdriver \\
Safeguard soap carton &  & Pen holder \\
Gatorade orange &  & \\
Shuanghui ham sausage &  & \\
\bottomrule
\end{tabular*}
\end{table}

\paragraph{Datasets.}
All datasets are stored in the LeRobot v2.1 format at 20~Hz with three $640\times480$ RGB views and 14-dimensional absolute joint positions.
Simulated demonstrations average 10.1~s (large set) and 10.3~s (small set). The 180 teleoperated demonstrations average 20.0~s (median 19.5~s). We retain 30 per object after quality control.
The \mbox{layout-only variant} preserves the mass, center of mass, friction coefficients, and coefficient of restitution specified in the object and basket assets. It uses clean rendering throughout, with no camera or sensor perturbations.
For the expert refinement ablation in Table~\ref{tab:expert}, each expert generates 4,400 simulated trajectories for the same 22 objects (200 per object) under full domain randomization. Each dataset has 30\% clean and 70\% randomized renderings.

\paragraph{Training configurations.}
Table~\ref{tab:train_cfg} summarizes the training runs. All \pizero models are fine-tuned in BF16 using AdamW with a learning rate of $2.5\times10^{-5}$, cosine decay, and 35 warm-up steps. The default model is trained on 40 A800 GPUs. State inputs are discretized and zeroed with probability 40\% during training; inference uses 10 denoising steps.

The INTACT configuration uses 90,000 AdamW updates (BF16 mixed precision, seed 3072). Each update uses 1,024 windows (128 per GPU on eight A800s). We draw 15\% of the samples from the first five windows of each episode and the rest from later windows. After 70,000 updates at $5\times10^{-5}$, we run the first 20,000 steps of a 30,000-step cosine decay toward $2.5\times10^{-5}$. We clip the gradient norm at 1.0. Weight decay is $10^{-3}$ except on the spectrally bounded SIGReg~\citep{balestriero2025lejepa} readout ($2\times10^{-2}$). Evaluation and deployment use exponential moving averages of parameters and batch normalization statistics (decay 0.999).

We apply Fourier amplitude mixing~\citep{xu2021fourier}, affine transforms, color jitter, and $202\times202$ crops (random in training, centered at evaluation). We select the head view for masking with probability 0.35 and each wrist view with probability 0.15. A learned token replaces each selected view, except that we retain the head view if all three are selected. We add Gaussian noise ($\sigma=0.1$) to the decoder's normalized command input and then zero it with probability 0.2. The predictor receives the clean command.
On the RTX PRO 5000 GPUs used for evaluation, inference takes 68.6~ms per query for \pizero and approximately 9.5~ms for INTACT.

\begin{table}[ht]
\centering
\small
\caption{\textbf{Training runs.} Frames are counted at 20~Hz. For \pizero, one epoch is one pass over all frames. For INTACT, we compute equivalent epochs by dividing the total number of sampled windows by the number of available windows ($N-1$ per $N$-frame episode).}
\label{tab:train_cfg}
\begin{tabular*}{\linewidth}{@{\extracolsep{\fill}}llrrr}
\toprule
Model & Training data & Traj. & Frames & Epochs \\
\midrule
 \pizero & Sim, 22 objects & 4,400 & $\sim$887K & 6 \\
INTACT & Sim, 22 objects & 4,400 & $\sim$887K & 104.4 \\
\midrule
\pizero & Real (teleop.), 6 objects & 180 & $\sim$72K & 6 \\
\pizero & Sim, 6 objects & 1,200 & $\sim$246K & 6 \\
\midrule
\pizero, layout only & Sim, 22 objects & 4,400 & $\sim$887K & 6 \\
\pizero, earlier expert & Sim, 22 objects & 4,400 & $\sim$887K & 6 \\
\bottomrule
\end{tabular*}
\end{table}

\FloatBarrier

\end{document}